\documentclass{article}

\usepackage{iclr2027_conference,times}

\usepackage{amsmath,amsfonts,bm}

\def\eqref#1{equation~\ref{#1}}

\def\1{\bm{1}}

\DeclareMathAlphabet{\mathsfit}{\encodingdefault}{\sfdefault}{m}{sl}
\SetMathAlphabet{\mathsfit}{bold}{\encodingdefault}{\sfdefault}{bx}{n}

\usepackage{graphicx}
\usepackage{wrapfig}
\usepackage{booktabs}
\usepackage{array}
\usepackage{longtable}
\usepackage{tabularx}
\usepackage{amsmath,amssymb}
\usepackage{amsthm}

\newtheorem{definition}{Definition}

\usepackage{xcolor}
\usepackage{colortbl}
\definecolor{vrecovered}{RGB}{223,240,226}
\definecolor{vofftarget}{RGB}{253,232,213}
\definecolor{vundecided}{RGB}{234,234,236}
\definecolor{bresolved}{RGB}{223,240,226}
\definecolor{bbeyondgrid}{RGB}{253,232,213}
\definecolor{bunresolved}{RGB}{234,234,236}
\definecolor{rowtint}{RGB}{240,240,240}
\usepackage{url}
\usepackage{enumitem}
\usepackage{xspace}
\usepackage{algorithm}
\usepackage{algpseudocode}
\newcommand{\algstage}[1]{\Statex \textcolor{orange!85!black}{\textit{// #1}}}
\algrenewcommand\algorithmiccomment[1]{\hfill{\footnotesize\color{black!55}$\triangleright$~#1}}
\usepackage{hyperref}

\newcommand{\NrosterScoredDrawn}{22}

\newcolumntype{L}[1]{>{\raggedright\arraybackslash}p{#1}}
\newcolumntype{Y}{>{\raggedright\arraybackslash}X}
\newcolumntype{Z}[1]{>{\hsize=#1\hsize\raggedright\arraybackslash}X}
\newcommand{\pmcell}[2]{#1 {\tiny$\pm$ #2}}

\newcommand{\bench}{\textsc{MirageBench}\xspace}
\newcommand{\pole}{\textsc{Pole}\xspace}

\iclrfinalcopy

\title{\textsc{MirageBench}: When Does Lagged Causal\\ Discovery Survive Latent Confounding?}

\author{Yutong Xia, See-Kiong Ng, Roger Zimmermann \\
National University of Singapore \\
\texttt{\{yutong.x,seekiong,dcsrz\}@nus.edu.sg}}

\begin{document}

\maketitle

\begin{abstract}
Latent confounding occurs when an unobserved common cause influences multiple observed variables, inducing dependence that can be mistaken for a direct causal relation.
Yet the reliability of causal discovery under increasing confounding remains difficult to assess.
In this work, we study this problem in observational multivariate time series generated by a stationary linear-Gaussian vector autoregression, where direct lagged relations provide an explicit structural target.
We introduce \bench, which preserves lagged-edge ground truth across confounding strengths and also varies the number of observed variables, record length, and the number of latent drivers.
To compare heterogeneous method outputs, we introduce \pole{}, an output-aware protocol that separately evaluates \textbf{\underline{P}}air ranking, \textbf{\underline{O}}perating points, \textbf{\underline{L}}ag localization, and \textbf{\underline{E}}rror control.
Controlled experiments reveal three findings.
First, under latent confounding, methods exhibit heterogeneous responses across evaluation layers, and near-perfect pair ranking can coexist with substantial false discoveries.
Second, under strong confounding, several selectors show lower false-discovery proportions at wider observed cross-sections, sometimes at a cost in edge power, whereas longer records at a fixed cross-section do not yield comparable error reduction.
Third, recovery depends on the selector, the number of latent drivers under the benchmark parameterization, and observational resources.
Together, these results show that \emph{reliability under latent confounding depends on what is evaluated, which selector is used, and what observational resources are available}.
Our code and benchmark are available at \url{https://github.com/yutong-xia/MirageBench}.
\end{abstract}

\section{Introduction}
\label{sec:intro}

Causal discovery aims to infer causal structure from observational data~\citep{assaad2022survey} and is valuable in domains such as climate science~\citep{RungeEarth2019}, neuroscience~\citep{SmithNeuro2011}, and epidemiology~\citep{DeyleEpi2016}, where controlled interventions are often costly, constrained, or infeasible. In these complex systems, however, the relevant processes are rarely fully observed: important common drivers may remain unmeasured. This gives rise to latent confounding, where an unobserved common cause influences multiple observed variables, creating associations that may be mistaken for direct causal relations~\citep{spirtes2000causation}.
This raises our central question: \emph{How reliable is causal discovery under latent confounding?}
Addressing this question empirically calls for two complementary benchmark requirements: \textbf{(1) controlled variation in latent confounding}, so that methods can be compared against the same underlying causal target as confounding strengthens; and \textbf{(2) evaluation that respects heterogeneous structural outputs}, since methods may return pair scores, selected graphs, or lag-resolved relations that support different structural claims.

We study this question in an \emph{observational multivariate time series} setting, where direct lagged relations provide an explicit structural target.
We vary two \emph{observational resources}: the number of observed variables $N$, also called the observed cross-section, and the record length $T$.
Existing time series benchmarks expose known graphs under configurable mechanisms~\citep{Lawrence2021DGP,TimeGraph2025,CausalDynamics2025} or examine graph recovery under graded or scenario-based violations of modelling assumptions~\citep{TCDArena2026,CausalCompass2026}.
However, these efforts do not jointly provide the two properties above: holding the direct-edge target fixed while varying latent confounding, and evaluating the distinct structural claims supported by heterogeneous outputs. This distinction matters because a common pair-level target can support shared comparisons, whereas lag placement and error control require information that a pair projection does not retain.
Once these requirements are met, a further empirical question is whether additional observational resources can mitigate the effects of confounding.

\begin{figure}[t]
  \centering
  \vspace{-1em}
  \includegraphics[width=\linewidth]{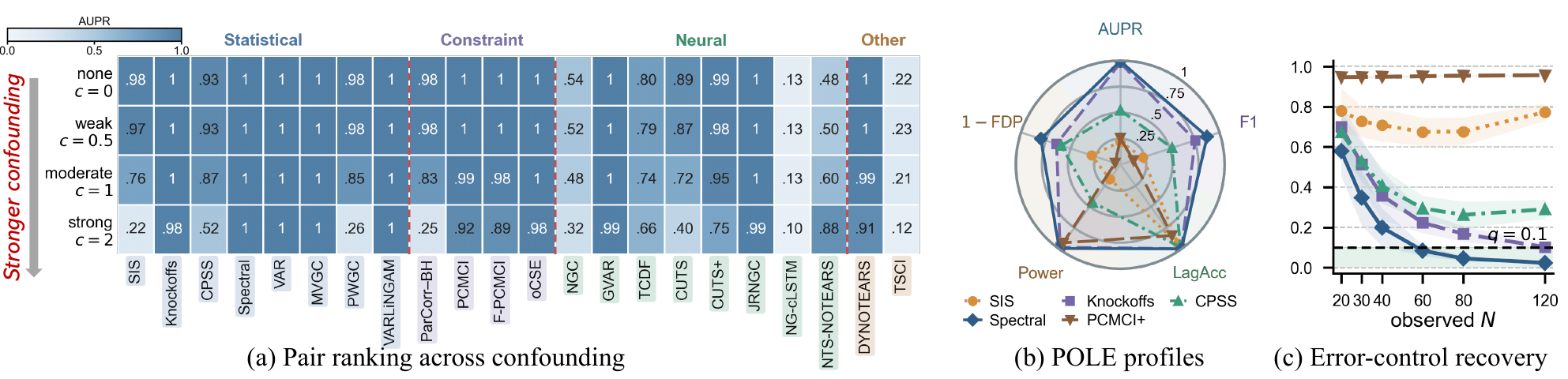}
  \vspace{-0.5em}
  \caption{Overview of \bench under latent confounding.
  (a) Pair AUPR by confounding strength and method family.
  (b) Five selectors across \pole{} under strong confounding: pair AUPR (P), reported-set pair F1 (O), conditional lag accuracy (L), and descriptive edge power and $1-\mathrm{FDP}$ (E).
  (c) Mean realized FDP as the number of observed variables increases under strong confounding.
  }
  \label{fig:profile}
\end{figure}

To address the first requirement, we introduce \bench, a benchmark for causal discovery under controlled latent confounding, where hidden common causes can create a ``mirage'' of direct causal relations absent from the ground truth.
Specifically, the generator provides exact ground truth for direct lagged relations among observed variables.
We hold this structure fixed while varying confounding strength, so that methods are evaluated against the same causal target across confounding levels.
Figure~\ref{fig:profile}a reveals heterogeneous responses: pair-ranking performance is nearly preserved for some methods, declines sharply for others, and improves in some cases.

To address the second requirement, we introduce \pole, an output-aware four-layer evaluation framework comprising \textbf{\underline{P}}air ranking, \textbf{\underline{O}}perating points, \textbf{\underline{L}}ag localization, and \textbf{\underline{E}}rror control.
Each method is evaluated at the layers supported by its returned output.
Figure~\ref{fig:profile}b illustrates why these distinctions matter: under strong confounding, \emph{good performance in one layer need not extend to the others}. For example, Spectral deconfounding~\citep{SpectralDeconfounding2020} retains near-perfect pair ranking (AUPR $0.996$), yet its selected set has \(1-\mathrm{FDP}\approx0.80\), meaning that about \(20\%\) of the reported edges are false on average, which is twice the benchmark target \(q=0.1\).

Beyond comparing method performance, \bench{} also enables controlled experiments for us to study how observational resources affect discovery under latent confounding and when error control can recover.
Figure~\ref{fig:profile}c illustrates the cross-section response using FDP (False Discovery Proportion, the fraction of selected edges that are false) as the number of observed variables increases.
Mean FDP decreases with the observed cross-section for several selectors, and Spectral deconfounding meets our empirical recovery criterion in this fixed-$T$ comparison (Section~\ref{sec:exp:resources}).
Longer records, however, show no comparable FDP reduction at a fixed cross-section in our experiments.
For spectral deconfounding on the crossed grid, the number of observed variables required for recovery increases with record length, and at the longest record none of the evaluated selectors recovers within the tested range (Section~\ref{sec:exp:resources}).
To summarize, our contributions are threefold:
\begin{itemize}[leftmargin=*]
\item \textbf{A benchmark with controlled confounding.}
We introduce \bench, which provides exact direct lagged-edge ground truth while varying confounding strength, observational resources, and the number of latent drivers.

\item \textbf{Output-aware, multi-layer evaluation.}
We introduce \pole{}, which maps compatible outputs to a shared pair-level view while separately evaluating pair ranking, operating points, lag localization, and error control wherever the returned output supports them.

\item \textbf{Benchmark-enabled scientific findings.}
Controlled experiments reveal: (i) under confounding, methods exhibit heterogeneous responses across layers, with near-perfect pair ranking yet false discoveries; (ii) under strong confounding, several selectors have lower FDP at wider cross-sections, sometimes at a cost in edge power, whereas longer records at a fixed cross-section offer no comparable FDP reduction; and (iii) recovery depends on selector, driver count under the benchmark parameterization, and observational resources.
\end{itemize}

\section{Related Work}
\label{sec:related}

\paragraph{Causal discovery under latent confounding.}
Causal discovery methods differ both in their assumptions about latent confounding and in the structural objects they return.
PCMCI and PCMCI+ assume causal sufficiency and return lagged links~\citep{PCMCI2019,PCMCIplus2020}, whereas LPCMCI, SVAR-FCI, and TS-ICD accommodate latent confounders and return partial ancestral or ancestral relations~\citep{LPCMCI2020,MalinskySpirtes2018,TSICD2023}.
Other approaches rely on additional structure: tensor-rank conditions can identify causal structure in discrete time series with latent confounders~\citep{TRTCD2027}, while joint analysis across multiple datasets can recover structure in the presence of partially observed contexts~\citep{JPCMCIplus2023}.
Factor-augmented VARs and low-rank structured-sparse VARs also model latent structure in high-dimensional dynamics~\citep{BernankeBoivinEliasz2005,BasuLiMichailidis2019}, but target factor-augmented structural analysis or sparse interaction recovery rather than the benchmark's formal error-control target over direct lagged-edge sets.
Score-based and neural time series methods instead expose lagged coefficients, pair-level scores, or learned structures under their own modelling assumptions~\citep{DYNOTEARS2020,TCDF2019,NeuralGranger2022}.
These outputs are not interchangeable and support different empirical claims, motivating evaluation that respects the information each method actually returns.

\paragraph{Time series causal discovery benchmarks.}
Benchmark designs trade experimental control against realism.
Controlled synthetic suites provide known graphs and configurable mechanisms~\citep{Lawrence2021DGP,TimeGraph2025,CausalDynamics2025}, while assumption-violation benchmarks systematically vary departures from modelling assumptions~\citep{TCDArena2026,CausalCompass2026}.
We also include adjacent works for context: a stochastic climate model used to benchmark teleconnection recovery~\citep{SAVAR2022}, a configurable causal-data generator without a fixed reported evaluation~\citep{CausalProfiler2025}, and synthetic tasks accompanying a method paper~\citep{PCMCI2019}.
Realism-oriented benchmarks use synthetic data designed to approximate observed dynamics, paired with derived graphs~\citep{CausalTime2024}, or real records with constructed or expert-specified references~\citep{CausalRivers2025,MogensenIndustrial2023}.
Mixed suites combine synthetic, hybrid, and real series~\citep{C4C2020}.
Table~\ref{tab:benchmark-overview} compares these works across six design dimensions (Appendix~\ref{app:relwork}).
TCD-Arena is the closest existing benchmark in scope.
Across the six methods they share, both benchmarks find broadly strong ranking performance under lagged hidden confounding.
\bench{} additionally combines controlled latent confounding with crossed variation in observed-variable count and record length under fixed direct-edge ground truth, and assesses an error-control target in prespecified method--setting families rather than claiming a theoretical FDR guarantee.

\begin{table}[t]
  \centering
  \vspace{-2em}
  \caption{Design dimensions in related benchmarks.
  See Appendix~\ref{app:relwork} for criteria and qualifications.}
  \label{tab:benchmark-overview}
  \scriptsize
  \setlength{\tabcolsep}{0.5pt}
  \renewcommand{\arraystretch}{0.95}
  \begin{tabular}{@{}L{4cm}>{\centering\arraybackslash}p{1.5cm}>{\centering\arraybackslash}p{1.6cm}>{\centering\arraybackslash}p{1.6cm}>{\centering\arraybackslash}p{1.6cm}>{\centering\arraybackslash}p{1.8cm}>{\centering\arraybackslash}p{1.65cm}@{}}
    \toprule
    \textbf{Benchmark}
      & \shortstack{\scriptsize\bfseries Ground\\\scriptsize\bfseries truth}
      & \shortstack{\scriptsize\bfseries Latent\\\scriptsize\bfseries confounding}
      & \shortstack{\scriptsize\bfseries Graded\\\scriptsize\bfseries confounding}
      & \shortstack{\scriptsize\bfseries\boldmath $N$ and $T$\\\scriptsize\bfseries variation}
      & \shortstack{\scriptsize\bfseries Multi-resolution \\\scriptsize\bfseries evaluation}
      & \shortstack{\scriptsize\bfseries Error-target\\\scriptsize\bfseries assessment} \\
    \midrule
    \mbox{PCMCI tasks~\citep{PCMCI2019}} & $\checkmark$ & & & & & \\
    \mbox{CauseMe/C4C~\citep{C4C2020}} & $\checkmark$ & $\checkmark$ & & $\checkmark$ & & \\
    \citet{Lawrence2021DGP} & $\checkmark$ & $\checkmark$ & $\checkmark$ & $\checkmark$ & & \\
    \mbox{SAVAR~\citep{SAVAR2022}} & $\checkmark$ & & & $\checkmark$ & & \\
    \mbox{CausalTime~\citep{CausalTime2024}} & $\checkmark$ & $\checkmark$ & & & & \\
    \mbox{Industrial~\citep{MogensenIndustrial2023}} & & & & & & \\
    \mbox{TimeGraph~\citep{TimeGraph2025}} & $\checkmark$ & $\checkmark$ & & & & \\
    CausalDynamics~\citep{CausalDynamics2025} & $\checkmark$ & $\checkmark$ & & & & \\
    \mbox{CausalRivers~\citep{CausalRivers2025}} & & $\checkmark$ & & $\checkmark$ & & \\
    CausalProfiler~\citep{CausalProfiler2025} & & & & & & \\
    \mbox{TCD-Arena~\citep{TCDArena2026}} & $\checkmark$ & $\checkmark$ & $\checkmark$ & $\checkmark$ & $\checkmark$ & \\
    \mbox{CausalCompass~\citep{CausalCompass2026}} & $\checkmark$ & $\checkmark$ & $\checkmark$ & $\checkmark$ & & \\
    \midrule
    \rowcolor{black!5}\textbf{\bench} (ours) & $\checkmark$ & $\checkmark$ & $\checkmark$ & $\checkmark$ & $\checkmark$ & $\checkmark$ \\
    \bottomrule
  \end{tabular}
\end{table}

\section{\bench: Benchmark Design}
\label{sec:method}
\label{sec:setup}

\begin{figure}[t]
  \centering
  \vspace{-1em}
  \includegraphics[width=\linewidth]{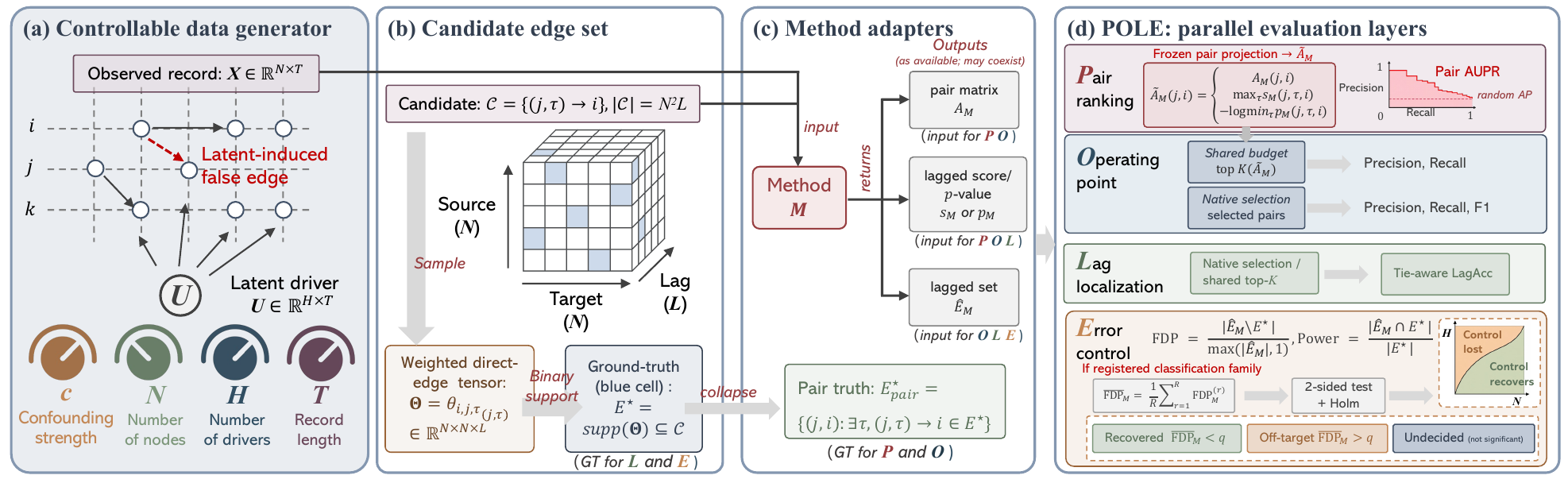}
  \caption{\bench workflow.
  GT: ground truth. AP: average precision.
  }
  \label{fig:pipeline}
\end{figure}

To study causal discovery under controlled latent confounding while comparing heterogeneous method outputs fairly, \bench{} combines a generator that holds the direct-edge target fixed as the latent term varies with the output-aware \pole{} evaluation protocol (Figure~\ref{fig:pipeline}).
We first define the task and then present the generator and evaluation protocol in the following subsections, respectively. Algorithms~\ref{alg:generator}--\ref{alg:tracks} give the complete procedures.

\textbf{Task and targets.}
We here study causal discovery from observational multivariate time series as a structured setting for evaluating the effects of latent confounding.
The observed record $\mathbf{X}=\{x_{i,t}\}\in\mathbb{R}^{N\times T}$ contains $N$ observed variables measured over $T$ time steps and may be influenced by $H$ unobserved latent drivers $\mathbf{U}=\{u_{h,t}\}\in\mathbb{R}^{H\times T}$.
A candidate edge $(j,\tau)\!\to\! i$ posits a direct effect of variable $j$ on variable $i$ after $\tau$ time steps, where $L$ is the maximum candidate lag, giving the lag-resolved candidate universe
\begin{equation}
  \mathcal{C} \;=\; \{(j,\tau)\!\to\! i : 1\leq i,j\leq N,\ 1\leq\tau\leq L\},
  \qquad |\mathcal{C}| = N^{2}L.
  \label{eq:candidate}
\end{equation}
Let $E^\star\subseteq\mathcal{C}$ denote the benchmark target, the set of ground-truth observed-to-observed direct lagged edges.
For pair-level evaluation, the cross-node pair universe and its collapsed truth are
\begin{equation}
  \mathcal{U}_{\mathrm{pair}}
  = \{(j,i):1\leq i,j\leq N,\ j\neq i\},
  \qquad
  E^\star_{\mathrm{pair}}
  = \left\{(j,i)\in\mathcal{U}_{\mathrm{pair}}:
  \exists\tau,\ (j,\tau)\!\to\! i\in E^\star\right\}.
  \label{eq:pair-truth}
\end{equation}
Self-lagged edges remain in the lag-resolved universe, whereas the common pair-level comparison is restricted to cross-node pairs and self-pairs are evaluated separately (Appendix Table~\ref{tab:selfpair}).
Our target is restricted to direct lagged edges; instantaneous effects, interventional distributions, and ancestral relations are outside the scope.

\vspace{-0.5em}
\subsection{Controllable generator}
\label{sec:method:gen}
\vspace{-0.5em}
\textbf{Direct-edge structure.}
A sparse coefficient tensor \(\boldsymbol{\Theta}=\{\theta_{i,j,\tau}\}\) assigns lagged direct effects over the candidate universe $\mathcal C$ of Eq.~\ref{eq:candidate}.
The generator instantiates the target $E^\star$ through the support of $\boldsymbol{\Theta}$, whose entry $\theta_{i,j,\tau}$ is the coefficient on $x_{j,t-\tau}$ in the equation generating $x_{i,t}$ below:
\begin{equation}
  E^\star
  = \{(j,\tau)\!\to\! i\in\mathcal{C}:\theta_{i,j,\tau}\neq 0\}.
  \label{eq:estar}
\end{equation}

\textbf{Latent confounding term.}
The generator samples $H$ independent latent drivers, each following a stable first-order autoregressive process (AR(1)):
\begin{equation}
  u_{h,t} \;=\; \rho\, u_{h,\,t-1} \;+\; \eta_{h,t},
  \qquad \eta_{h,t}\overset{\mathrm{iid}}{\sim}\mathcal{N}(0,1),
  \qquad |\rho|<1.
  \label{eq:driver}
\end{equation}
Each driver reaches a configured group of observed variables, and for each variable in that group the generator samples a signed loading $b_{i,h}$ and a lag $\ell_{i,h}\in\{1,\ldots,L\}$, with $b_{i,h}=0$ outside the group.
Because the lag is variable-specific, one driver can appear at different offsets across variables, creating an apparent directed lagged association where no direct edge exists, while the scalar $c\ge0$ scales the latent confounding term.

\textbf{Observed dynamics.}
Given the direct-edge structure and the latent drivers above, each observed variable \(x_{i,t}\) follows a linear-Gaussian dynamic model:
\begin{equation}
  \begin{aligned}
  x_{i,t} \;=\;&
  \sum\nolimits_{\tau=1}^{L} \sum\nolimits_{j=1}^{N} \theta_{i,j,\tau}\, x_{j,\,t-\tau}
  \;+\;
  c \sum\nolimits_{h=1}^{H} b_{i,h}\, u_{h,\,t-\ell_{i,h}}
  \;+\;
  \varepsilon_{i,t},
  \end{aligned}
  \label{eq:gen}
\end{equation}
Here $\varepsilon_{i,t}\overset{\mathrm{iid}}{\sim}\mathcal{N}(0,\sigma_\varepsilon^2)$ is independent observation noise.
The first term follows the structure encoded by $\boldsymbol{\Theta}$, while the second is the latent confounding term, which adds latent variation without changing $\boldsymbol{\Theta}$ or $E^\star$.
Setting $c=0$ removes it, and larger $c$ strengthens its contribution.
Appendix~\ref{app:generator} details edge sampling, stability control, and the generator variants.

\textbf{Scope of the generator.}
This setting is a controlled test bed rather than a realism claim.
It provides exact direct lagged-edge truth, an explicitly parameterized latent confounding term scaled by $c$, and independent control over observational resources and the number of latent drivers.
The dynamics are linear and stationary with Gaussian innovations, the latent drivers are AR(1) processes, and the direct-effect and loading magnitudes are drawn from fixed ranges (Appendix Table~\ref{tab:gen-defaults}).
These choices hold the observed-to-observed direct structure fixed across confounding levels before adding nonlinear dynamics or domain-specific structure.

\vspace{-0.5em}
\subsection{POLE evaluation}
\label{sec:method:layers}
\vspace{-0.5em}

A method may return structural scores, selected relations, or lag-resolved information.
\emph{Pair-level evaluation} asks whether a direct relation exists at any candidate lag, whereas \emph{lag-level evaluation} additionally asks whether the correct delay is identified.
A returned object enters every layer its capabilities support, and the four layers are reported separately with no composite score (Table~\ref{tab:pole}).

\textbf{Pair ranking and operating points.}
For score-bearing outputs, a \emph{frozen projection} fixed before evaluation constructs the pair-level score $\widetilde{A}_M$: it takes the maximum over lags for per-lag strengths, $-\log$ of the minimum for per-lag $p$-values, and native pair scores directly.
Pairs without a returned score receive that method's worst score, so every projected ranking covers the same cross-node pair universe $\mathcal{U}_{\mathrm{pair}}$.
The P layer evaluates the full projected ranking against $E^\star_{\mathrm{pair}}$.
The O layer evaluates its top-$K{=}N$ pairs and, separately, the pair projection of an available reported selected set.

\begin{table}[t]
  \centering
  \vspace{-2em}
  \caption{The four \pole{} layers. $\mathrm{AP}_{\mathrm{rand}}$ is the random-ranking reference, and Appendix~\ref{app:interface} gives the full admission and scoring rules.}
  \label{tab:pole}
  \footnotesize
  \setlength{\tabcolsep}{3pt}
  \begin{tabularx}{\linewidth}{
  @{}>{\raggedright\arraybackslash\hsize=0.82\hsize}X
  >{\raggedright\arraybackslash\hsize=1.22\hsize}X
  >{\raggedright\arraybackslash\hsize=1.45\hsize}X
  >{\centering\arraybackslash\hsize=0.36\hsize}X
  >{\raggedright\arraybackslash\hsize=1.15\hsize}X@{}}
    \toprule
    Layer & Required output & Scored object & Truth & Metrics \\
    \midrule
    \textbf{P}air ranking & pair score & full pair ranking $\widetilde{A}_M$ & $E^\star_{\mathrm{pair}}$ & pair AUPR; $\mathrm{AP}_{\mathrm{rand}}$ \\
    \addlinespace
    \textbf{O}perating points & pair score or selected set & shared budget: $\mathrm{TopK}_{K=N}(\widetilde{A}_M)$;\newline reported set: selected pairs & $E^\star_{\mathrm{pair}}$ & precision, recall; selected-set F1 \\
    \addlinespace
    \textbf{L}ag localization & lag information & true pairs in $Q_L$ & $E^\star$ & LagAcc; denominator \\
    \addlinespace
    \textbf{E}rror control & reported lagged set & $\widehat{E}_M$ & $E^\star$ & FDP, power \\
    \bottomrule
  \end{tabularx}
\end{table}

\textbf{Lag localization.}
The evaluated pair set $Q_L$ is formed from the pair projection of a reported selected set when available and otherwise from the top-$K{=}N$ projected pair ranking.
Lag accuracy is computed only over the true pairs in $Q_L$, with lags tied for best sharing credit, and the number of such pairs is reported as the denominator.
A zero denominator leaves lag accuracy missing rather than zero.
Algorithm~\ref{alg:tracks} gives the full tie and missing-output rules.

\textbf{Error control.}
The E layer evaluates a reported lagged-edge set $\widehat{E}_M$ against the exact lag-resolved truth $E^\star$.
We use $q\in(0,1)$ as the benchmark reference error level, and a method's native nominal target, when present, is recorded separately.
\begin{definition}[False-discovery metrics]
\label{def:fdr}
Assume $E^\star\neq\varnothing$.
For any reported edge set $\widehat{E}\subseteq\mathcal{C}$, the realized \textbf{False Discovery Proportion (FDP)} and \textbf{power} are
\begin{equation}
  \mathrm{FDP}(\widehat{E}) = \frac{|\widehat{E} \setminus E^\star|}{\max(|\widehat{E}|, 1)},
  \qquad
  \mathrm{Power}(\widehat{E}) = \frac{|\widehat{E} \cap E^\star|}{|E^\star|}.
  \label{eq:fdp}
\end{equation}
The \textbf{False Discovery Rate (FDR)} of $M$ is
$\mathrm{FDR}_{M} = \mathbb{E}\!\left[\mathrm{FDP}(\widehat{E}_{M})\right]$,
where the expectation is over repeated benchmark instances and any method randomness at a fixed configuration.
At the fixed benchmark configuration, the FDR target is met when $\mathrm{FDR}_{M}\leq q$.
\end{definition}

\subsection{Recovery classification protocol}
\label{sec:method:classification}

Mean realized FDP estimates $\mathrm{FDR}_M$, but a mean below $q$ does not establish recovery.
Formal classification is restricted to prespecified method--setting families of E-layer selectors that return lag-resolved direct-edge sets under the common FDP/FDR estimand and reference level $q$.
At each setting in such a family, a multiplicity-corrected two-sided test on run-level FDP values classifies the selector as \emph{recovered} when the evidence places $\mathrm{FDR}_M$ below $q$, \emph{off-target} when it places it above $q$, and \emph{undecided} otherwise.
These empirical verdicts do not imply selector-level control guarantees.
\begin{definition}[Empirical recovery threshold]
\label{def:boundary}
Fix $T$, $c$, $q$, and a prespecified classification family for selector $M$.
At fixed $H$, if the recovered set is nonempty and monotone over evaluated $N$, the empirical recovery threshold is $N_M^\star(H;T,c,q)=\min\{N:(N,H)\text{ is classified recovered}\}$, with the minimum over evaluated $N$.
The threshold is family-dependent through multiplicity correction.
\end{definition}
Otherwise, no scalar threshold is reported (Appendix~\ref{app:classification}).
$N_M^\star$ concerns error control only; we examine selected-set size and edge power separately when assessing whether recovery is vacuous (Section~\ref{sec:exp:boundary}).

\begin{figure}[b]
  \centering
  \includegraphics[width=\linewidth]{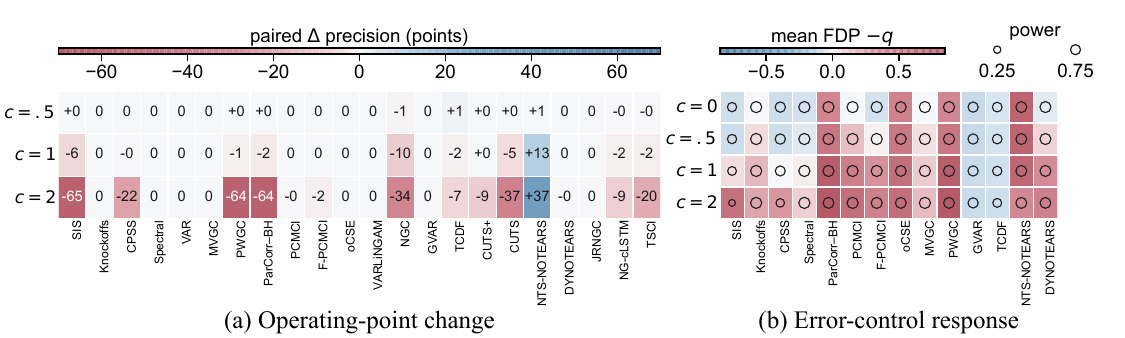}
  \vspace{-1em}
  \caption{Within-layer responses to confounding.
(a) Change in pair precision at the shared $K{=}N$ operating point relative to matched $c{=}0$.
(b) Realized $\mathrm{FDP}-q$ for reported lagged-edge sets, with circle area indicating edge power; panel (b) is descriptive.}
  \label{fig:rq1layers}
  \vspace{-1em}
\end{figure}

\vspace{-0.5em}
\section{Experiments}
\label{sec:experiments}
\vspace{-0.5em}

We organize the experiments around three Research Questions (RQs).
\begin{itemize}[leftmargin=*,itemsep=1pt]
  \item \textbf{RQ1.} How does causal discovery respond to increasing latent confounding across evaluation layers?
  \item \textbf{RQ2.} When discovery degrades under confounding, which additional observations help?
  \item \textbf{RQ3.} What determines whether and where error control can recover?
\end{itemize}

\textbf{Experimental settings.}
The headline experiments use pervasive latent confounding, with hidden drivers loading on all observed variables and maximum lag $L=2$ unless stated otherwise.
Each RQ uses a controlled slice rather than a full factorial design, with the remaining parameters fixed within each comparison (Appendix Table~\ref{tab:experiments}).
Unless stated otherwise, each setting is evaluated over $30$ runs, and every metric is computed within a run before its mean and variability are summarized across runs.
Appendix~\ref{app:repro} gives the per-result settings and implementation details.

\textbf{Compared methods.}
We quantitatively compare \NrosterScoredDrawn{} methods across four families, detailed in Appendix Table~\ref{tab:methodcontract}.
The Statistical group comprises SIS~\citep{SIS2008}, Knockoffs~\citep{FixedX2015,ModelX2018}, CPSS~\citep{CPSS2013}, Spectral deconfounding (spectral transform followed by debiased Lasso and pooled BH at $q_M{=}0.1$)~\citep{SpectralDeconfounding2020,DoublyDebiasedLasso2022}, VAR and pairwise Granger causality (PWGC)~\citep{Granger1969}, multivariate Granger causality (MVGC)~\citep{MVGC2014}, and VARLiNGAM~\citep{VARLiNGAM2010}.
The Constraint group comprises PCMCI~\citep{PCMCI2019}, F-PCMCI~\citep{FPCMCI2023}, oCSE~\citep{OCSE2015}, and a partial-correlation--BH (ParCorr--BH) comparator implemented in this benchmark, which tests each candidate edge by partial correlation conditioning on the target's own lags and applies Benjamini--Hochberg at $\alpha=0.1$.
The Neural group comprises Neural Granger in its cMLP and cLSTM variants~\citep{NeuralGranger2022} (NGC and NG-cLSTM in the figures), GVAR~\citep{GVAR2021}, TCDF~\citep{TCDF2019}, CUTS~\citep{CUTS2023}, CUTS+~\citep{CUTSplus2024}, JRNGC~\citep{JRNGC2024}, and NTS-NOTEARS~\citep{NTSNOTEARS2021}, and the Other group comprises DYNOTEARS~\citep{DYNOTEARS2020} and TSCI~\citep{TSCI2024}.

\textbf{Evaluation protocol.}
We use the \pole{} metrics of Section~\ref{sec:method:layers}, with the shared operating-point budget fixed at $K{=}N$.
Formal recovery verdicts follow Section~\ref{sec:method:classification} and are restricted to the prespecified method--setting families used in Sections~\ref{sec:exp:resources} and~\ref{sec:exp:boundary}, and all other results are descriptive.
Appendix~\ref{app:classification} gives the full family definitions and multiplicity corrections.

\subsection{Multi-layer responses to confounding}
\label{sec:exp:layers}

To address \textbf{RQ1}, we vary confounding strength $c$ over four levels at the headline setting $N{=}40$, $H{=}1$, $T{=}600$, and $L{=}2$, and evaluate each output at the \pole{} layers it admits.
Within each run, the layout, $\boldsymbol{\Theta}$, and $E^\star$ are shared across strengths, so the comparison is structure-matched, and the $c{=}0$ reference uses an independent noise realization while the positive strengths share one.
We first report the response within each layer and then ask whether these responses agree.

\textbf{Pair ranking.}
Pair-ranking responses are highly heterogeneous across confounding strengths (Figure~\ref{fig:profile}a).
Several methods retain near-ceiling AUPR even at $c{=}2$, whereas SIS, ParCorr--BH, and several pairwise or marginal alternatives deteriorate sharply, and NTS-NOTEARS improves on this grid.
The observed ordering aligns more closely with what each score conditions on than with broad method family: within the Statistical group, marginal or pairwise scores such as SIS and PWGC deteriorate, whereas Knockoffs and spectral deconfounding remain near the ceiling.
We treat this as an empirical association rather than a mechanism claim.

\textbf{Operating points.}
Precision at the shared budget $K{=}N$ changes little for several methods as confounding strengthens (Figure~\ref{fig:rq1layers}a).
By contrast, SIS, ParCorr--BH, and PWGC lose more than sixty percentage points by $c{=}2$, while NTS-NOTEARS gains.
Robustness at the fixed decision budget is therefore method-specific rather than shared across the evaluated methods.

\textbf{Lag localization.}
Conditional lag accuracy is comparatively stable across confounding strengths for several lag-capable methods, although some outputs deteriorate and NTS-NOTEARS improves (Appendix Figure~\ref{fig:crosslayer-delta}).
For these methods, confounding leaves lag placement among the true pairs entering their lag-evaluation sets largely intact.
Complete four-strength trajectories are reported in Appendix Table~\ref{tab:pltrajectory}.

\textbf{Error control.}
Reported selected sets exhibit a different response (Figure~\ref{fig:rq1layers}b): as confounding strengthens, mean realized FDP exceeds $q{=}0.1$ for several selectors while substantial edge power remains.
Thus, degradation in error control need not arise from simply recovering fewer true edges.

\begin{figure}[t]
  \centering
  \vspace{-2em}
  \includegraphics[width=\linewidth]{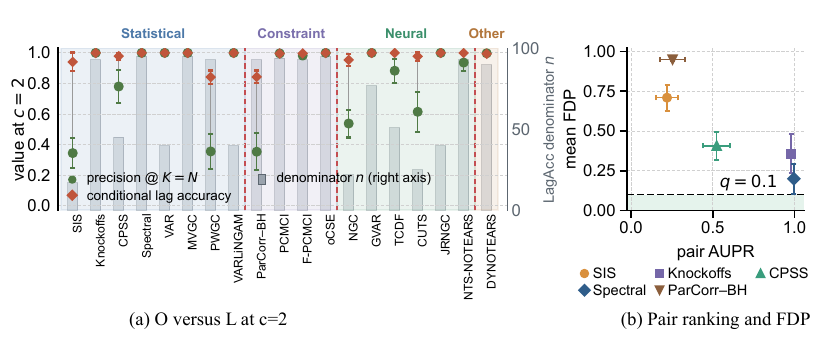}
  \vspace{-1em}
  \caption{Cross-layer contrasts under strong confounding, $c{=}2$.
  (a) Shared-budget pair precision and conditional lag accuracy, with gray bars showing the mean LagAcc denominator.
  (b) Pair AUPR versus mean realized FDP.
  Error bars denote one standard deviation (SD).}
  \label{fig:crosslayer}
  \vspace{-1em}
\end{figure}

\textbf{Cross-layer contrasts.}
The within-layer responses do not move together (Figure~\ref{fig:crosslayer}).
First, operating-point selection and lag localization are separable.
SIS, PWGC, ParCorr--BH, Neural Granger, and CUTS have only modest precision at the shared $K{=}N$ budget, yet achieve conditional lag accuracy above $0.8$ among the true pairs entering their lag-evaluation sets (Figure~\ref{fig:crosslayer}a).
The gray bars show that these conditional denominators vary widely, so high lag accuracy over a small evaluated set should not be read as broad pair retrieval.
Second, high pair AUPR does not imply low selected-set error (Figure~\ref{fig:crosslayer}b).
Spectral deconfounding ranks pairs near-perfectly (AUPR $0.996$) while its mean realized FDP is $0.200$.
Pair ranking therefore measures ordering quality, not error control.
At this setting, comparable FDP inflation also appears under independent per-variable latent forcing for Spectral deconfounding and Knockoffs, whereas the SIS loss and NTS-NOTEARS gain in pair AUPR do not (Appendix Table~\ref{tab:shared-private}).

Together, the within-layer responses and cross-layer contrasts show that \textbf{\emph{performance under latent confounding has no single failure mode}}.
Responses vary across methods and evaluation layers, and strong performance in one layer need not carry over to another.

\subsection{Effects of observational resources}
\label{sec:exp:resources}

To address \textbf{RQ2}, we examine how increasing the number of observed variables \(N\) or the record length \(T\) affects realized FDP and edge power under confounding.
We first study how performance changes when varying \(N\) and \(T\) separately, and then use the \((N,H,T)\) grid to identify the combinations at which error control is recovered.

\begin{figure}[t]
  \centering
  \vspace{-1em}
  \includegraphics[width=0.92\linewidth]{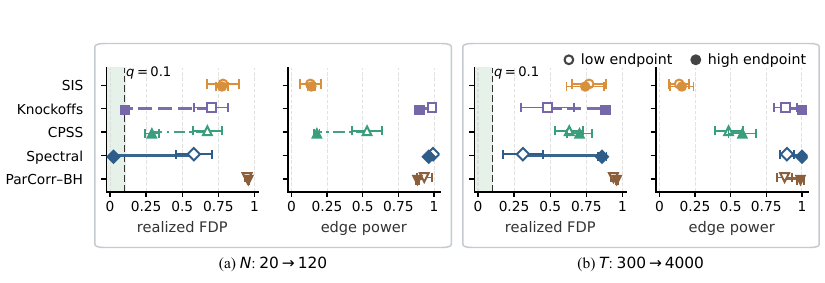}
  \caption{Resource-endpoint contrasts under strong confounding.
  (a) Mean realized FDP and edge power at $N{=}20$ and $120$ ($T{=}600$).
  (b) The same metrics at $T{=}300$ and $4000$ ($N{=}20$).
  Hollow and filled markers denote the lower and upper endpoints, and error bars show one SD.
  }
  \label{fig:resource-endpoints}
\end{figure}

\textbf{Separate effects of cross-section and record length.}
The two observational resources produce qualitatively different, selector-dependent responses (Figure~\ref{fig:resource-endpoints}).
Spectral deconfounding gives the clearest contrast: along $N$ at $T{=}600$ its mean realized FDP falls by more than an order of magnitude while power stays near one ($0.580$ to $0.024$), whereas along $T$ at $N{=}20$ it moves to higher FDP.
Knockoffs also lowers FDP sharply along $N$, whereas CPSS does so at a substantial cost in power and SIS and ParCorr--BH show little or no improvement.
Systems at different $N$ are generated independently rather than by adding nodes to one system, so the $N$ path compares generated problem instances.
When a fixed $20$-variable core is observed within growing cross-sections, FDP on the core edges still falls for spectral deconfounding but only partly for Knockoffs and CPSS (Appendix Table~\ref{tab:nested-core}).
For spectral deconfounding and Knockoffs, the same resource trends persist under private AR(1) forcing but are amplified by sharing (Appendix Table~\ref{tab:forcing-resources}).

\textbf{Record length at a fixed cross-section.}
At fixed $N{=}20$, the prespecified record-length family shows no hidden recovery between the endpoints.
Across five selectors, five record lengths, and $c\in\{1,2\}$, none of the $50$ cells is recovered, $46$ are off-target, and four SIS cells at $c{=}1$ are undecided (Appendix Figure~\ref{fig:taxis}).
At this cross-section, longer records restore none of the five selectors over the evaluated range.
At $N{=}20$, the rise in FDP with record length persists under full, half, and quarter loading for both spectral deconfounding and Knockoffs, although it weakens as loading becomes sparser (Appendix Table~\ref{tab:loading-record}).

\textbf{Cross-section and record length together.}
The crossed grid reveals a stronger result: longer records do not merely fail to substitute for a wider cross-section, they shift the spectral recovery threshold in $N$ outward.
On this grid, which classifies $150$ cells per selector at $c{=}2$, the threshold for spectral deconfounding at a single latent driver widens roughly threefold across the evaluated record lengths and is right-censored at the longest (Figure~\ref{fig:boundary} and Appendix Table~\ref{tab:nht-thresholds}).
At the longest record no selector recovers within the evaluated range of $N$.
The shift is not a collapse of power: for both spectral deconfounding and Knockoffs, mean realized FDP rises with $T$ at every $N$ and driver count while the selected set grows and edge power ends higher than it began.
At $N{=}20$, $H{=}1$, and $c{=}2$, FDP instead decreases with $T$ for both selectors at the same number of selected lagged edges, supporting an operating-point explanation (Appendix Table~\ref{tab:matched-operating}).

Together, these results show that \textbf{\emph{cross-section and record length have distinct, selector-dependent effects under confounding}}.
Here, wider cross-sections show lower realized FDP for several selectors, sometimes at a cost in power, whereas longer records show no comparable FDP reduction at fixed $N{=}20$.

\subsection{Error-control recovery regimes and boundaries}
\label{sec:exp:boundary}

To address \textbf{RQ3}, we ask what determines whether and where error control can recover.

\begin{figure}[t]
  \centering
  \vspace{-2em}
  \includegraphics[width=1\linewidth]{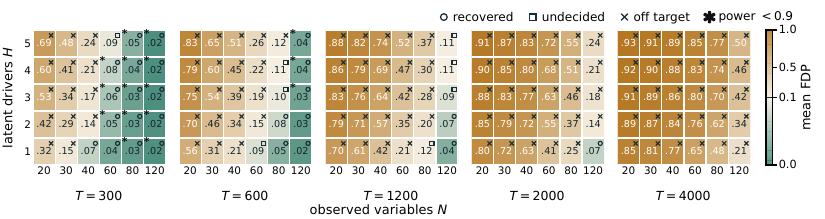}
  \caption{
  Mean realized FDP of Spectral deconfounding on the \((N,H)\) grid under strong confounding, one panel per record length $T$.
  Cell fill and the printed value give mean realized FDP, and the markers give the frozen classifier verdict as drawn in the legend.
  }
  \label{fig:boundary}
\end{figure}

\textbf{Number of latent drivers.}
Under the benchmark parameterization, the recovery boundary for spectral deconfounding at $T{=}600$ moves outward as the number of latent drivers $H$ increases, from $N^\star{=}80$ for $H\in\{1,2\}$ to $N^\star{=}120$ for $H\ge3$ (Figure~\ref{fig:boundary}).
In a separate $30$-cell classification family with each variable's latent energy held at its $H{=}1$ value, this threshold still moves outward with $H$ (Appendix Table~\ref{tab:energy-normalized}), so the driver-count effect is not explained by total latent energy alone.
The other classified selectors show no comparable recovery pattern.
This is consistent with the dense-confounding regime for which spectral deconfounding is designed.
All reported $N^\star$ values are estimated at $c{=}2$, so their dependence on confounding strength is not characterized here.

The numerical boundary also depends on the prespecified multiplicity family.
At $H{=}1$, the same run-level values yield $N^\star{=}60$ under the earlier $30$-cell family but $80$ under the crossed-grid $150$-cell family, so the difference reflects correction width rather than the data (Appendix~\ref{app:classification}).
We therefore report each $N^\star$ with its family, using the $150$-cell family for crossed-grid results and the prespecified $30$-cell family for Table~\ref{tab:persistence}.

\textbf{Selector dependence.}
Recovery is strongly selector-specific on the crossed grid.
Spectral deconfounding is the only selector with recovery thresholds, resolving $13$ of its $25$ evaluated slices (Appendix Table~\ref{tab:nht-thresholds}).
The Knockoffs screen has recovered cells at the shortest record, but no scalar threshold because the larger $N{=}120$ cells are undecided.
Its threshold is unresolved at $T{=}600$, and all cells are off-target thereafter.
CPSS is off-target in all $150$ evaluated cells (Appendix~\ref{app:rq3}).
Thus, the recovery boundary is not shared across selectors.

\begin{table}[t]
  \centering
  \caption{Sensitivity analyses in the earlier $(N,H)$ classification family, for spectral deconfounding at $H{=}1$, $c{=}2$, and $T{=}600$.
  Thresholds are thus on that family's scale, where the headline is $N^\star{=}60$.}
  \label{tab:persistence}
  \footnotesize
  \setlength{\tabcolsep}{5pt}
  \begin{tabular}{@{}llrr@{}}
\toprule
Variation & Setting & \multicolumn{1}{c}{Threshold $N^\star$} & \multicolumn{1}{c}{Power there} \\
\midrule
\rowcolor{rowtint}
\textbf{Earlier-family headline} & $q=0.1,\;L=2,$ full loading & $N^\star=60$ & 1.00 \\
\addlinespace[1.5pt]
\textbf{Matched level $q_M{=}q$} & 0.05 & $N^\star=80$ & 0.99 \\
 & 0.20 & $N^\star=60$ & 1.00 \\
\addlinespace[1.5pt]
\textbf{Loading breadth} & 0.25 of nodes & $N^\star=120$ & 0.99 \\
 & 0.50 of nodes & $N^\star=120$ & 0.98 \\
 & 1.00 of nodes & $N^\star=60$ & 1.00 \\
\addlinespace[1.5pt]
\textbf{Maximum lag $L$} & $L=1$ & $N^\star=30$ & 0.99 \\
 & $L=3$ & $N^\star=60$ & 0.98 \\
\bottomrule
\end{tabular}

\end{table}

\textbf{Boundary sensitivity.}
The spectral-deconfounding boundary persists across the prespecified sensitivity analyses but shifts with the data-generating regime (Table~\ref{tab:persistence}).
Restricting the latent loading from all observed variables to one half or one quarter moves $N^\star$ from $60$ to $120$, whereas reducing the maximum lag from $L{=}2$ to $L{=}1$ lowers it to $30$.
These thresholds are reached at near-unit power, and additional controls indicate that the shifts are not explained by edge prevalence alone (Appendix~\ref{app:rq3}).

Together, within the evaluated linear-Gaussian generator, these results show that \emph{\textbf{recovery is not a fixed property of a method}}. It is a regime property jointly determined by the selector, the driver-count and latent-energy regime, observational resources, and other generator conditions.

\vspace{-0.5em}
\section{Conclusion}
\label{sec:conclusion}
\vspace{-0.5em}

\bench{} provides a controlled benchmark for causal discovery under latent confounding, combining exact lagged-edge ground truth with output-aware \pole{} evaluation.
Across the evaluated regimes, methods show no single failure mode under latent confounding: increasing the cross-section and the record length have distinct, selector-dependent effects on realized FDP and edge power, and error-control recovery is selector- and regime-dependent.
These results shift attention from whether a method works to which structural claims remain reliable, and under what conditions.
The benchmark is currently limited to controlled synthetic systems and finite grids.
Formal recovery verdicts apply only to the prespecified lagged-selection families, other methods are evaluated descriptively, and FCI-family methods are excluded because the current ground truth does not define their latent-projected target.
Future work should extend the recovery analysis beyond the sampled grid and the current dynamics, and test whether these regimes persist in observational systems with independently established causal structure.

\subsection*{AI use statement}

In this work, we used generative AI tools to provide feedback on experimental design, interpretation of results, mathematical assistance and consistency checking. We did not use generative AI to generate experimental data or write mathematical proofs. Additionally, we used generative AI for language editing and assistance with code. We reviewed all AI-assisted work: numerical claims were verified against the underlying experimental outputs, and AI-assisted code and mathematical content were checked by the authors. We take responsibility for the final content of this work, including text, claims, and artifacts produced with the aid of generative AI.

\subsection*{Reproducibility statement}

We release the \bench{} generator, method adapters, \pole{} evaluation pipeline, configurations, and documentation needed to run the benchmark.
The main generation and evaluation procedures are given in Section~\ref{sec:method} and Algorithms~\ref{alg:generator}--\ref{alg:tracks}, with complete methodological and implementation details in the appendices.
Unless stated otherwise, experiments use $30$ runs with metrics computed per run before aggregation.
Appendix~\ref{app:repro} records software versions, method settings, and per-result configurations.
External implementation dependencies are documented in the released repository.

\bibliography{ref}
\bibliographystyle{iclr2027_conference}

\clearpage
\appendix
\newcommand{\fullwidthtabular}{%
  \renewenvironment{tabular}[1]{\csname tabular*\endcsname{\linewidth}{@{\extracolsep{\fill}}##1}}{\csname endtabular*\endcsname}}

\section{Preliminaries}
\label{app:defs}

Table~\ref{tab:notation} collects the symbols used throughout the appendix.

\begin{table}[h]
\centering
\caption{Notation used in the appendix. The benchmark reference level $q$ is distinct from any method-native nominal target $q_M$.}
\label{tab:notation}
\small
\setlength{\tabcolsep}{4pt}
\begin{tabular}{@{}llL{5.7cm}@{}}
\toprule
Symbol & Type & Meaning \\
\midrule
$N$ & scalar & number of observed variables \\
$T$ & scalar & record length \\
$L$ & scalar & maximum lag \\
$\mathbf X=\{x_{i,t}\}$ & array & observed multivariate record \\
$\boldsymbol{\Theta}=\{\theta_{i,j,\tau}\}$ & tensor & direct-edge coefficient tensor \\
$\mathbf U=\{u_{h,t}\}$, $\mathbf B=\{b_{i,h}\}$ & array / matrix & latent drivers and their loadings \\
$c$, $H$ & scalars & confounding strength and number of latent drivers \\
$\mathcal C$, $E^\star$ & sets & candidate lagged-edge universe and direct-edge truth \\
$\mathcal U_{\mathrm{pair}}$, $E^\star_{\mathrm{pair}}$ & sets & ordered cross-node pair universe and any-lag pair truth \\
$\widehat E_M$ & set & lag-resolved set returned by configured method $M$ \\
$q$ & scalar & benchmark reference error level \\
$\overline{\mathrm{FDP}}_M(z;T,c)$ & scalar & mean realized FDP over runs at $z=(N,H)$ \\
$\widehat{\mathcal R}_M(T,c;q)$ & set & evaluated cells classified recovered \\
$N^\star_M(H;T,c,q)$ & scalar & first sustained recovered $N$ on the evaluated grid \\
$\mathcal{L}^\star_{ji}$ & set & true lags of the ordered pair $(j,i)$ \\
$\lambda_{M,s}$ & parameters & configured parameters of method $M$ at setting $s$, such as a native level or selection budget \\
\bottomrule
\end{tabular}
\end{table}

\begin{definition}[Confounding-induced false edge]
\label{def:confinduced}
For $c>0$, a false reported edge $(j,\tau)\!\to\! i\in\widehat E_M\setminus E^\star$ is \textbf{confounding-induced} when its source and target share an injected latent driver.
\end{definition}
A reported false edge may be confounding-induced, when its endpoints share an injected latent driver, or may arise from other sources such as observation noise and finite-sample estimation error.
Realized FDP counts both kinds, because the confounding-induced label is generator-level metadata rather than a second scoring rule.
The label does not prove that the shared driver was the unique cause of an individual error, and it cannot be assigned from a real observed record alone, so every reported recovery result uses total FDP.
Here, a false edge is a reported directed edge that is absent from the direct-edge ground truth.
This differs from a confounded causal effect, where the estimate of a true causal relation is biased by confounding, and from a bidirected edge in acyclic directed mixed graphs (ADMGs) and partial ancestral graphs (PAGs)~\citep{richardson2002ancestral}, which marks latent common causation without asserting a direct edge.

\subsection{Recovery classification}
\label{app:classification}

For each selector-setting pair, the FDR estimand is $\mu=\mathbb E[\mathrm{FDP}(\widehat E_M)]$, estimated by
\begin{equation}
  \overline{\mathrm{FDP}}_M(z;T,c)
  =\frac{1}{R}\sum_{r=1}^{R}\mathrm{FDP}\!\left(\widehat E_M^{(r)}(z)\right).
  \label{eq:meanfdp}
\end{equation}
The selector families, grids, and multiplicity rules were fixed in dated internal analysis plans before their corresponding results were inspected, not registered externally.
The classifier tests $H_0:\mu=q$ two-sided with a one-sample $t$-test on the $R=30$ run-level values.
After results inspection, the original $p=0$ convention for zero-variance cells was corrected: their $t$ statistic is undefined, so the amended rule assigns a conservative non-rejection placeholder $p=1$ and leaves them undecided.
A Holm correction at $\alpha=0.05$ is applied separately within each selector's own prespecified set of evaluated cells, never jointly across selectors.
Bootstrap intervals shown with some means are descriptive and do not determine the labels.
The earlier $(N,H)$ analysis fixed three selectors before its results were seen, each corrected over its own $30$-cell family at $c{=}2$; the separately prespecified record-length analysis covers five selectors, each corrected jointly over its $10$ evaluated $(T,c)$ settings.
In the crossed grid at $c{=}2$, each of the same three selectors is corrected over all $150$ evaluated $(N,H,T)$ cells, so every comparison across record lengths is made inside one correction family.

\begin{definition}[Evaluated settings and empirical recovery boundary]
\label{def:boundary-formal}
Let $\mathcal N_{\mathrm{eval}}$ and $\mathcal H_{\mathrm{eval}}$ be the finite evaluated values and $\mathcal Z_{\mathrm{eval}}\subseteq\mathcal N_{\mathrm{eval}}\times\mathcal H_{\mathrm{eval}}$ the evaluated cells.
Under the classifier above, define
\begin{equation}
  \widehat{\mathcal R}_M(T,c;q)
  =\{z\in\mathcal Z_{\mathrm{eval}}:z\text{ is classified recovered}\}.
  \label{eq:recovered-region}
\end{equation}
Two cells are adjacent when they agree in one coordinate and are consecutive along the other evaluated coordinate.
The \textbf{empirical recovery boundary} is the set of adjacent pairs with exactly one member in $\widehat{\mathcal R}_M(T,c;q)$.
\end{definition}

\begin{definition}[Empirical recovery threshold]
\label{def:recovery}
For fixed $H$, let $\mathcal N_{\mathrm{eval}}(H)=\{N:(N,H)\in\mathcal Z_{\mathrm{eval}}\}$.
If a recovered cell is followed by a non-recovered cell at a larger evaluated $N$, we withhold the scalar threshold and report cell-wise classifications, even if a later recovered tail exists.
Otherwise, when at least one cell is recovered, the grid threshold is
\begin{equation}
\begin{aligned}
N^\star_M(H;T,c,q)=\min\{N\in\mathcal N_{\mathrm{eval}}(H):{}&
(N',H)\text{ is classified recovered}\\
&\text{for every evaluated }N'\ge N\}.
\end{aligned}
\label{eq:nthreshold}
\end{equation}
If no cell is recovered, the threshold is recorded as $>N_{\max}(H)$, where $N_{\max}(H)=\max\mathcal N_{\mathrm{eval}}(H)$, when every evaluated $N$ at that $H$ is off-target, and as unresolved when at least one cell is undecided.
Neither status claims that no finite $N$ can recover.
\end{definition}

\section{Method Details of \bench{}}
\label{app:construction}

\subsection{Controllable generator}
\label{app:generator}

The generator implements Eqs.~\ref{eq:driver} and~\ref{eq:gen}.
Each candidate direct edge is sampled independently, with configured bonuses for self-lags and designated spatial pairs; nonzero coefficients receive a random sign and a magnitude in the configured range.
The lag matrices are assembled into a VAR companion matrix, and the entire coefficient tensor is rescaled until its spectral radius is below the configured cap.
This scalar rescaling preserves the support $E^\star$.
Each latent driver loads onto a configured group of $\min(g,N)$ observed variables, drawn without replacement, through signed weights and node-specific lags, with $g{=}200$ in the headline grids, giving full loading there.
The configured edge-sampling probability, direct-effect magnitude range, coefficient clip, and spatial radius and bonus are listed in Table~\ref{tab:gen-defaults} rather than repeated in the algorithm.
The magnitude ranges define a controlled reference regime rather than domain-specific estimates.
In the structural equation, the scalar $c$ scales only the latent confounding term.
Table~\ref{tab:gen-defaults} lists the shared generator defaults.

\begin{algorithm}[t]
\caption{\bench{} generator.}
\label{alg:generator}
\small
\begin{algorithmic}[1]
\Statex \textbf{Input:} registered generator setting $s$ and run index $r$, with the recorded random state for $(s,r)$. Setting $s$ specifies $N,T,T_{\mathrm{burn}},L,c,H$, group-size cap $g$, $\rho,[b_{\mathrm{lo}},b_{\mathrm{hi}}],\sigma_\varepsilon$, alignment, and spectral cap $r^\star$, together with the registered edge-sampling, coefficient-range, clipping, and spatial parameters of Table~\ref{tab:gen-defaults}
\algstage{Step 1: spatial layout.}
\State Place $N$ nodes on the synthetic unit square and form the spatial adjacency $\mathcal{A}$
\algstage{Step 2: direct lagged graph.}
\State Sample the sparse direct-edge tensor $\boldsymbol{\Theta}$ over $(i,j,\tau)$, $\tau\le L$, boosting pairs chosen by \emph{alignment} relative to $\mathcal{A}$, then rescale $\boldsymbol{\Theta}$ to a VAR companion radius $<r^\star$
\State Set the ground-truth edges $E^\star=\{(j,\tau)\!\to\! i : \theta_{i,j,\tau}\neq 0\}$
\algstage{Step 3: latent drivers.}
\State Initialize $\mathbf{U}\gets\mathbf{0}_{H\times(T+T_{\mathrm{burn}}+L)}$ and empty group, loading, and node-lag metadata
\If{$c>0$ \textbf{and} $H>0$}
  \For{$h = 1,\dots,H$}
    \State Draw the AR(1) driver $u_{h,t}=\rho\,u_{h,t-1}+\eta_{h,t}$, $\eta_{h,t}\!\sim\!\mathcal{N}(0,1)$, and a node group $G_h$ of $\min(g,N)$ observed variables drawn without replacement
    \For{$i\in G_h$}
      \State Draw $b_{i,h}\!\sim\!\pm\,\mathrm{Unif}[b_{\mathrm{lo}},b_{\mathrm{hi}}]$ and $\ell_{i,h}\in[L]$
    \EndFor
    \State Set $b_{i,h}=0$ for $i\notin G_h$
  \EndFor
\Else
  \State Make no latent-driver, group, loading, or node-lag random draws
\EndIf
\algstage{Step 4: time series rollout.}
\State Initialize the observed array to zero and draw independent Gaussian values for $x_{i,t}$, $t\in[L]$
\For{$t = L+1,\dots,L+T_{\mathrm{burn}}+T$}
  \For{$i = 1,\dots,N$}
    \State $x_{i,t}=\sum_{\tau=1}^{L}\sum_{j=1}^{N} \theta_{i,j,\tau}\,x_{j,t-\tau} + c\sum_{h=1}^{H} b_{i,h}\,u_{h,t-\ell_{i,h}} + \varepsilon_{i,t}$, $\varepsilon_{i,t}\!\sim\!\mathcal{N}(0,\sigma_\varepsilon^2)$
  \EndFor
\EndFor
\algstage{Step 5: output separation.}
\State Extract the final $T$ steps as $\mathbf{X}$ after the $L$ initialization and $T_{\mathrm{burn}}$ burn-in steps
\State Package $\mathbf{X}$ as method-facing data without $E^\star$, $\boldsymbol{\Theta}$, or latent metadata
\State \Return the method-facing data and evaluator metadata to the benchmark runner
\end{algorithmic}
\end{algorithm}

\subsection{Evaluation pipeline}
\label{app:algorithms}

Algorithms~\ref{alg:bench} and~\ref{alg:tracks} specify the common loop and the output-aware per-run evaluators.
Each method receives the same observed record within a cell, while $E^\star$ and latent metadata remain evaluator-only.
The four layer reports remain separate, and no composite score is formed.

\begin{algorithm}[h]
\caption{\bench{} evaluation loop.}
\label{alg:bench}
\small
\begin{algorithmic}[1]
\Statex \textbf{Input:} prespecified evaluation settings $\mathcal{S}$ and their run indices, configured methods and adapters $\mathcal{M}$, frozen projection and evaluation rules $\Pi$, and the documented classification protocol $\mathcal{P}$ where applicable
\State \textbf{Initialise:} per-run reports $\mathcal{D}\gets\varnothing$
\algstage{Stage 1: per-run evaluation.}
\For{$s\in\mathcal{S}$ and each required run index $r$ for $s$}
  \State Retrieve or prepare once the fixed record $\mathbf{X}_{s,r}$ and evaluator-side truth $E^\star_{s,r}$ under the fixed lineage
  \State Derive $\mathcal{C}_s$, $\mathcal{U}_s$, and $E^\star_{\mathrm{pair},s,r}$ from $s$, $E^\star_{s,r}$, and the frozen rules $\Pi$
  \For{each configured method $M\in\mathcal{M}$}
    \State Make the same $\mathbf{X}_{s,r}$ available to $M$
    \State $I_{M,s,r}\gets$ construct the admissible method-facing instance from $\mathbf{X}_{s,r}$ and allowed metadata
\Statex \Comment{truth withheld}
    \State $O_{M,s,r}\gets$ call the configured adapter, its method-specific preprocessing, and $M$ on $I_{M,s,r}$
    \State Preserve every returned score, selected-set, and lag component that is present without inventing absent components
    \State $D_{M,s,r}\gets\mathrm{EvaluateLayers}(O_{M,s,r},E^\star_{s,r},E^\star_{\mathrm{pair},s,r},\mathcal{C}_s,\mathcal{U}_s,\Pi,\lambda_{M,s})$ using Algorithm~\ref{alg:tracks}
    \State Store $(s,r,M,O_{M,s,r},D_{M,s,r})$ in $\mathcal{D}$
  \EndFor
\EndFor
\algstage{Stage 2: aggregate run-level metrics.}
\State Aggregate each per-run metric in $\mathcal{D}$ over the required runs, taking means and standard deviations of the per-run values rather than recomputing nonlinear metrics such as F1 from aggregated inputs
\algstage{Stage 3: classify eligible families.}
\If{$\mathcal{P}$ registers the experiment, settings, lineage, run counts, and multiplicity family}
  \State Assemble the complete prespecified family. Retain every absent or incomplete cell in the family at $p=1$, so the family size and every other cell's correction are unchanged
  \State Apply the frozen batch classification in $\mathcal{P}$ to the family \Comment{incomplete cells cannot recover}
\EndIf
\State \Return descriptive summaries and any classifications admitted by $\mathcal{P}$
\end{algorithmic}
\end{algorithm}

\begin{algorithm}[h]
\linespread{0.97}\selectfont
\caption{Per-run \pole{} evaluation.}
\label{alg:tracks}
\small
\begin{algorithmic}[1]
\Statex \textbf{Input:} returned object $O$, truth $E^\star$ and $E^\star_{\mathrm{pair}}$, universes $\mathcal{C}$ and $\mathcal{U}$, frozen score, set, operating-point, and lag rules $\Pi$, and configured parameters including $K{=}N$
\State \textbf{Initialise:} $\mathrm{report}\gets\varnothing$ and $\mathbf{s}_{\mathrm{pair}}\gets\mathrm{NA}$ \Comment{NA: unsupported, not zero}
\algstage{P. Pair ranking.}
\If{$O$ carries a legal per-pair or per-candidate score, not only a set-membership indicator}
  \State $\mathbf{s}_{\mathrm{pair}}\gets\mathrm{ProjectScores}(O,\mathcal{U};\Pi)$ using $\max_\tau s$, $-\log\max(\min_\tau p,10^{-300})$, clipping $p$ below at $10^{-300}$, or the declared matrix identity $S[j,i]=s(j\!\to\!i)$. Fill unanswered pairs with $O$'s worst score
  \State Add tie-averaged average precision, reported as pair AUPR, against $E^\star_{\mathrm{pair}}$, the expected random-ranking average precision of Eq.~\ref{eq:aprand}, and prevalence as separate quantities on $\mathcal{U}$
\EndIf
\algstage{O. Operating points.}
\If{$\mathbf{s}_{\mathrm{pair}}\neq\mathrm{NA}$}
  \State Evaluate the top $K{=}N$ projected pairs, sharing a score tie at the cutoff by its expected fraction
  \State Add pair precision and recall for this run at the shared budget
\EndIf
\If{$O$ carries a reported selected set, including an empty set}
  \State $Q_{\mathrm{reported}}\gets\mathrm{ProjectSet}(O,\mathcal{U};\Pi)$ by selection at any lag with pair deduplication, or by the pair-set identity, then restrict to $\mathcal{U}$
  \State Add pair precision, recall, and F1 for this run at $Q_{\mathrm{reported}}$
\EndIf
\algstage{L. Lag localization.}
\If{$O$ carries lag information}
  \If{$O$ carries a reported selected set, including an empty set}
    \State $Q_L\gets\mathrm{ProjectSet}(O,\mathcal{U};\Pi)$
  \ElsIf{$O$ carries a legal score}
    \State $Q_L\gets$ the top-$K$ pair set from $\mathrm{ProjectScores}(O,\mathcal{U};\Pi)$ at $K{=}N$, breaking a tie at the cutoff by the universe's fixed enumeration order
  \Else
    \State $Q_L\gets\mathrm{NA}$
  \EndIf
  \If{$Q_L\neq\mathrm{NA}$}
    \State For each $(j,i)\in Q_L$, let $A_{ji}$ contain all greatest-strength or smallest-$p$ lags when per-lag values exist, and otherwise the reported lag set or $\varnothing$
    \State $\mathcal{T}\gets Q_L\cap E^\star_{\mathrm{pair}}$
    \If{$|\mathcal{T}|>0$}
      \State Set $a_{ji}\gets |A_{ji}\cap\mathcal{L}^\star_{ji}|/|A_{ji}|$ when $|A_{ji}|>0$, and $a_{ji}\gets0$ otherwise, where $\mathcal{L}^\star_{ji}=\{\tau:(j,\tau)\!\to\! i\in E^\star\}$ is the set of true lags for that pair
      \State Add $|\mathcal{T}|^{-1}\sum_{(j,i)\in\mathcal{T}}a_{ji}$ and denominator $|\mathcal{T}|$ \Comment{ties share credit}
    \Else
      \State Add a missing lag-localization value and denominator $0$
    \EndIf
  \Else
    \State Add a missing lag-localization value
  \EndIf
\EndIf
\algstage{E. Error control.}
\If{$O$ carries a selected lagged set $\widehat E\subseteq\mathcal{C}$ satisfying the E-layer contract}
  \State Add $\mathrm{FDP}=|\widehat E\setminus E^\star|/\max(1,|\widehat E|)$ \Comment{empty set: FDP $0$}
  \State Add edge power $|\widehat E\cap E^\star|/|E^\star|$ when $|E^\star|>0$, and $\mathrm{NA}$ otherwise
\EndIf
\State \Return $\mathrm{report}$
\end{algorithmic}
\end{algorithm}

\subsection{Benchmark interface and evaluation tracks}
\label{app:interface}

This subsection makes explicit the interface rules underlying Algorithm~\ref{alg:tracks} and Section~\ref{sec:method:layers}.

\paragraph{Method-facing instance and output interface.}
A method receives the observed record $\mathbf X$, candidate universe $\mathcal C$, maximum lag, and permitted structural metadata. The direct-edge truth $E^\star$ and latent drivers are evaluator-only objects. A returned output may carry one or more of the following components: a selected \emph{lagged set}, lag-resolved evidence as scores or $p$-values, a pair-level output as a score, matrix, or selected set, or a structured graph such as a PAG. Structured graphs are declared by the schema but are not scored because the corresponding latent-projected truth has not been derived for this generator. Layer membership follows the capabilities carried by the returned object, not a mutually exclusive method category.
The primary evaluation scores positive-lag candidates only: PCMCI uses $\tau_{\min}=1$, while VARLiNGAM and DYNOTEARS are scored on their lagged coefficients. Appendix~\ref{app:lag0} analyzes their lag-0 outputs separately.

\paragraph{Random-ranking reference for pair AUPR.}
Pair AUPR is tie-averaged average precision, obtained by averaging exactly over all orders within each score-tie group.
For scored universe $\mathcal U$ and positive set $P$, the exact expected average precision under random ranking is
\begin{equation}
  \mathrm{AP}_{\mathrm{rand}}(P,\mathcal U)
  = \frac{1}{g}\left[H_g+\frac{p-1}{g-1}(g-H_g)\right],
  \qquad g=|\mathcal U|,\quad p=|P\cap\mathcal U|,
  \label{eq:aprand}
\end{equation}
where $H_g$ is the $g$th harmonic number.
This finite-universe expectation, rather than prevalence $p/g$, is the random-ranking reference for average precision.
It is an expected value under random ranking, not a lower bound: a single random ranking, or a poor method, can fall below it.

\paragraph{Self-pairs.}
The common pair-level target is restricted to cross-node relations, while self-lags remain in the lag-resolved candidate universe.
Because autoregressive self-links are typically much stronger than cross-node relations, including them would change the composition of the pair-level task, so Table~\ref{tab:selfpair} reports the corresponding sensitivity rather than treating the restriction as innocuous.
Including self-pairs changes pair AUPR only modestly for most methods, which indicates that the cross-node comparisons are not an artifact of the restriction.

\begin{table}[t]
  \centering
  \caption{Self-pair sensitivity of pair AUPR at $c{=}2$, $N{=}40$, and $H{=}1$ over $30$ runs.
  ``Including self'' evaluates the joint pair universe with self-pairs included, ``Change'' is taken against the cross-node value in Table~\ref{tab:pltrajectory}, and ``Self pairs only'' evaluates self-pairs alone.}
  \label{tab:selfpair}
  \scriptsize
  \begin{tabular}{@{}lccc@{}}
\toprule
Method & Including self & Change & Self pairs only \\
\midrule
SIS & 0.232 & $+0.012$ & 0.539 \\
Knockoffs & 0.980 & $+0.001$ & 0.996 \\
CPSS & 0.536 & $+0.012$ & 0.712 \\
Spectral deconf. & 0.996 & $+0.000$ & 1.000 \\
ParCorr--BH & 0.266 & $+0.011$ & 0.612 \\
PCMCI & 0.927 & $+0.006$ & 0.990 \\
F-PCMCI & 0.891 & $+0.002$ & 0.922 \\
oCSE & 0.909 & $-0.076$ & 0.291 \\
VAR & 0.998 & $+0.000$ & 1.000 \\
MVGC & 0.996 & $+0.000$ & 1.000 \\
PWGC & 0.276 & $+0.012$ & 0.608 \\
VARLiNGAM & 0.998 & $+0.000$ & 1.000 \\
Neural Granger & 0.329 & $+0.013$ & 0.623 \\
GVAR & 0.994 & $+0.001$ & 1.000 \\
TCDF & 0.665 & $+0.009$ & 0.893 \\
CUTS+ & 0.758 & $+0.010$ & 0.916 \\
CUTS & 0.412 & $+0.013$ & 0.747 \\
NTS-NOTEARS & 0.889 & $+0.009$ & 0.953 \\
DYNOTEARS & 0.915 & $+0.007$ & 0.987 \\
TSCI & 0.112 & $-0.005$ & 0.291 \\
\bottomrule
\end{tabular}

\end{table}

\paragraph{Method contracts.}
Table~\ref{tab:methodcontract} records each evaluated method's group, field-importance tier, adapter output, admitted \pole{} layers, and membership in the earlier frozen three-selector $(N,H)$ classification family. A dash marks an unsupported layer rather than a zero-valued result, so a method without a configured lagged selected set receives no E-layer FDP, power, or recovery verdict.
E-layer membership is recorded from the set a method's adapter actually returns, and that set has three provenances.
It is native for the screens, the knockoff constructions, and the constraint-based methods; it is formed by the benchmark's fixed multiple-testing rule for the Granger variants, the PCMCI variants, and the ParCorr--BH comparator; and for GVAR, TCDF, NTS-NOTEARS, and DYNOTEARS it rests on a benchmark-side rule applied to a continuous output, a weight threshold for the two NOTEARS variants and a lag attached by the evaluator to a pair-level selection for the other two.
The last group's error-control values therefore depend on a benchmark choice as well as on the method.
Methods whose native output is a structured graph are absent from the table and receive no layer scores at all.
LPCMCI is the evaluated instance of this case: its partial ancestral graph asserts ancestral direction together with adjacency, the benchmark truth is one-hop, and no latent-projected or ancestral ground truth is defined here to score it against (Appendix~\ref{app:diagnostics}).

\begin{table}[h]
  \centering
  \fullwidthtabular
  \caption{Method outputs and \pole{}-layer admission under the benchmark adapters. \textbf{Class.} indicates membership in the earlier frozen three-selector $(N,H)$ recovery-classification family, and $^\dagger$ denotes methods evaluated in the benchmark but not included in the frozen method set of Figure~\ref{fig:profile}. Spectral, NGC, and NG-cLSTM abbreviate Spectral deconfounding, Neural Granger, and Neural Granger (cLSTM).}
  \label{tab:methodcontract}
  \scriptsize
  \setlength{\tabcolsep}{3pt}
  \begin{tabular}{@{}llcllc@{}}
\toprule
Method & Group & Tier & Adapter output & Layers & Class. \\
\midrule
SIS & Statistical & A & lagged set, scored & P\,O\,L\,E & -- \\
Knockoffs &  & A & lagged set, scored & P\,O\,L\,E & Yes \\
CPSS &  & A & lagged set, sel.\ prob. & P\,O\,L\,E & Yes \\
Spectral deconf. &  & A & lagged set, scored & P\,O\,L\,E & Yes \\
VAR &  & A & lagged coefficients & P\,O\,L\,-- & -- \\
PWGC &  & A & pairwise $F$ & P\,O\,L\,E & -- \\
MVGC &  & A & conditional $F$ & P\,O\,L\,E & -- \\
VARLiNGAM &  & A & lagged coefficients & P\,O\,L\,-- & -- \\
\midrule
PCMCI & Constraint & A & lagged set, $p$ & P\,O\,L\,E & -- \\
ParCorr--BH &  & A & lagged set, $p$ & P\,O\,L\,E & -- \\
F-PCMCI &  & A & lagged set, $p$ & P\,O\,L\,E & -- \\
oCSE &  & A & lagged set, entropy & P\,O\,L\,E & -- \\
\midrule
Neural Granger & Neural & A & lagged scores, support & P\,O\,L\,-- & -- \\
Neural Granger (cLSTM)$^\dagger$ &  & B & pair matrix & P\,O\,--\,-- & -- \\
GVAR &  & B & lagged scores & P\,O\,L\,E & -- \\
TCDF &  & A & pair, one delay & P\,O\,L\,E & -- \\
CUTS &  & B & lagged matrix & P\,O\,L\,-- & -- \\
CUTS+ &  & A & pair matrix & P\,O\,--\,-- & -- \\
JRNGC$^\dagger$ &  & A & shared-model Jacobian & P\,O\,L\,-- & -- \\
NTS-NOTEARS &  & A & lagged weights & P\,O\,L\,E & -- \\
\midrule
DYNOTEARS & Other & A & lagged weights & P\,O\,L\,E & -- \\
TSCI &  & A & pair score & P\,O\,--\,-- & -- \\
\bottomrule
\end{tabular}

\end{table}

\section{Experimental Settings}
\label{app:repro}

\subsection{Method configurations and native targets}
\label{app:repro:methods}

The evaluated methods divide into those implemented in this benchmark from their published procedures and those run from their authors' released code.
\begin{itemize}[leftmargin=*,itemsep=1pt]
  \item \textbf{Implemented here.} The marginal screen~\citep{SIS2008}, the knockoff screens~\citep{FixedX2015,ModelX2018}, CPSS~\citep{CPSS2013}, spectral deconfounding~\citep{SpectralDeconfounding2020,DoublyDebiasedLasso2022}, VAR and pairwise Granger causality~\citep{Granger1969}, multivariate Granger causality~\citep{MVGC2014}, VARLiNGAM~\citep{VARLiNGAM2010}, and the ParCorr--BH comparator, under the settings of Table~\ref{tab:method_hparams}.
  \item \textbf{Run from the authors' released implementations, unmodified.} PCMCI~\citep{PCMCI2019}, F-PCMCI~\citep{FPCMCI2023}, and the LPCMCI diagnostic~\citep{LPCMCI2020} through Tigramite\footnote{https://github.com/jakobrunge/tigramite}; the TSKI sampler~\citep{TSKI2025} through \texttt{knockpy}\footnote{https://github.com/amspector100/knockpy}; oCSE~\citep{OCSE2015} through its maintainer's package; and Neural Granger in its cMLP and cLSTM variants~\citep{NeuralGranger2022}, GVAR~\citep{GVAR2021}, TCDF~\citep{TCDF2019}, CUTS~\citep{CUTS2023}, CUTS+~\citep{CUTSplus2024}, JRNGC~\citep{JRNGC2024}, NTS-NOTEARS~\citep{NTSNOTEARS2021}, DYNOTEARS~\citep{DYNOTEARS2020}, and TSCI~\citep{TSCI2024} from their own repositories.
\end{itemize}
Each released implementation runs in the environment its own pins require, and the released repository records the source repository, commit, and licence of every one.

The LPCMCI diagnostic records Tigramite 5.2.6.7, while the earlier runs of the other two predate a correction to the version probe and record only that the package was present.
Every knockoff result on the $(N,H)$ family and the crossed grid uses the configured second-order Gaussian model-X construction with an equicorrelated $s$ and a single block, pinned by configuration rather than selected at runtime.
The TSKI diagnostic alone uses \texttt{knockpy} 1.3.2's Gaussian semidefinite-program sampler, averaging its statistic over five block subsamples at block fraction $0.3$.
Runs use NumPy 1.26.4, SciPy 1.11.4, and scikit-learn 1.2.2; recorded CPython patch versions vary within 3.11 but use the same numerical stack.
Where a method exposes a nominal level it receives a native target of $q_M=0.1$ unless stated otherwise.
Other methods use their configured threshold or selection budget.

\begin{table}[h]
\centering
\caption{Settings of the principal set-returning methods.}
\label{tab:method_hparams}
\scriptsize
\setlength{\tabcolsep}{4pt}
\renewcommand{\arraystretch}{1.08}
\begin{tabularx}{\linewidth}{@{}lY@{}}
\toprule
Method & Setting \\
\midrule
Marginal screen (SIS) & Top $0.02$ fraction of the lagged cross-correlation ranking \\
Knockoff, headline & $q_M=0.1$, lasso statistic, knockoff+ aggregation, one full block, Gaussian construction \\
Knockoff, TSKI variant & Time-series construction with $5$ blocks, sampling fraction $0.3$, and \texttt{knockpy}'s semidefinite-program Gaussian sampler \\
CPSS & $50$ subsamples, frequency threshold $\pi_{\mathrm{thr}}=0.6$, selection budget $q_{\mathrm{select}}=3$ \\
Spectral deconfounder & $q_M=0.1$, singular-value trim, Benjamini--Hochberg over per-edge $p$-values \\
ParCorr--BH & Partial-correlation tests conditioning on the target's own lags at $\alpha=0.1$, followed by Benjamini--Hochberg \\
\bottomrule
\end{tabularx}
\end{table}

\paragraph{Native targets and statistical guarantees.}
\label{app:targets}

Table~\ref{tab:methods} records the native statistical target of representative evaluated and adjacent methods together with the condition under which that target holds.
Pair AUPR, pair F1, lag accuracy, realized FDP, and a method's native guarantee are distinct claims, and a native guarantee such as FDR control for multiple testing~\citep{BH1995}, variable selection~\citep{FixedX2015,ModelX2018,TSKI2025}, or Granger and PC-style graph recovery~\citep{chaudhry2017uncertainty,li2009controlling,strobl2019estimating} attaches to its own assumptions and error object, so it does not transfer automatically to direct lagged-edge FDP under latent confounding.

\begin{table}[h]
  \centering
  \caption{Native targets and assumptions of representative evaluated and adjacent methods.
  The last column records how the native guarantee relates to the benchmark's direct-edge FDP target.
  BH: Benjamini--Hochberg.}
  \label{tab:methods}
  \scriptsize
  \setlength{\tabcolsep}{2.5pt}
  \renewcommand{\arraystretch}{1.08}
  \begin{tabularx}{\linewidth}{@{}Z{0.91}Z{0.91}Z{0.79}Z{1.27}Z{1.37}Z{0.75}@{}}
    \toprule
    Method & Group (family) & Output & Native target & Required condition & Relation to benchmark FDP target \\
    \midrule
    Marginal / SIS~\citep{SIS2008} & Statistical (marginal screening) & ranked edges & Screening; sure-screening, not FDR & Marginal-correlation faithfulness; sparsity & No FDP guarantee \\
    Fixed-X / Model-X / TSKI knockoffs~\citep{FixedX2015,ModelX2018,TSKI2025} & Statistical (Model-X) & directed lagged edges & FDR, finite-sample or asymptotic by regime & Fixed design; known or parametric feature law; TSKI assumptions & FDR guarantee under different assumptions \\
    CPSS~\citep{CPSS2013} & Statistical (stability selection) & directed lagged edges & Bounds selections of low-selection-probability covariates, not FDR & CPSS conditions (exchangeability-free base result) & Bounds low-probability selections, not FDP \\
    Spectral deconfounder~\citep{DoublyDebiasedLasso2022,SpectralDeconfounding2020} & Statistical (spectral regression) & directed lagged edges & Sparse estimation or coefficient inference, not edge-set FDR & Dense hidden confounding & No edge-set FDR guarantee \\
    ParCorr--BH comparator & Constraint group (rule-based comparator implemented here) & directed lagged edges & Discoveries from BH-adjusted partial-correlation tests, not an edge-set FDR guarantee & Causal sufficiency; valid partial-correlation $p$-values & No edge-set FDR guarantee \\
    \midrule
    CUTS+~\citep{CUTSplus2024} & Neural (message-passing Granger) & pair-level summary graph & Continuous score per node pair, no lag index & No nominal FDR target; irregular sampling is its regime & Different scored object \\
    \bottomrule
  \end{tabularx}
\end{table}

\subsection{Generator defaults and experiment matrix}
\label{app:repro:settings}

Table~\ref{tab:gen-defaults} defines the generator defaults once, and Table~\ref{tab:experiments} records what each experiment family varies and fixes relative to them.

\begin{table}[h]
\centering
\caption{Shared generator defaults, used by every experiment unless Table~\ref{tab:experiments} states otherwise.}
\label{tab:gen-defaults}
\scriptsize
\setlength{\tabcolsep}{4pt}
\begin{tabularx}{\linewidth}{@{}Yl@{\hspace{16pt}}Yl@{}}
\toprule
Parameter & Default & Parameter & Default \\
\midrule
Maximum lag $L$ & $2$ & Latent AR coefficient $\rho$ & $0.5$ \\
Burn-in & $300$ & Latent-loading magnitude & $[0.3,0.6]$ \\
Direct-edge sampling probability & $0.01$ & Spatial radius & $0.30$ \\
Direct-effect magnitude & $[0.25,0.45]$ & Alignment & misaligned \\
Coefficient clip & $0.5$ & Observation-noise standard deviation & $1.0$ \\
Spectral-radius cap & $0.90$ & Spatial edge bonus & $0.10$ \\
\bottomrule
\end{tabularx}
\end{table}

\begin{table}[h]
\centering
\caption{Experiment matrix relative to Table~\ref{tab:gen-defaults}.
Latent drivers are unobserved, with full loading unless a row varies it, and the benchmark reference level is $q{=}0.1$.
Main-text and appendix figures report subsets of these experiment families.}
\label{tab:experiments}
\scriptsize
\setlength{\tabcolsep}{3pt}
\begin{tabular}{@{}L{3.0cm}L{4.9cm}L{3.2cm}r@{}}
\toprule
Experiment & Varied axis & Fixed setting & Runs \\
\midrule
Confounding response & $c\in\{0,0.5,1,2\}$ & $N=40$, $H=1$, $T=600$ & $30$ \\
Earlier $(N,H)$ family & $N\in\{20,30,40,60,80,120\}$, $H\in\{1,\ldots,5\}$ & $c=2$, $T=600$ & $30$ \\
Record-length trajectory & $T\in\{300,600,1200,2000,4000\}$, $c\in\{1,2\}$ & $N=20$, $H=1$ & $30$ \\
Crossed-grid family & $N\in\{20,\ldots,120\}\times H\in\{1,\ldots,5\}\times T\in\{300,\ldots,4000\}$ & $c=2$ & $30$ \\
Prespecified sensitivity & matched level $q_M{=}q\in\{0.05,0.2\}$, loading breadth $\in\{0.25,0.5\}$, or $L\in\{1,3\}$, each over $N\in\{20,\ldots,120\}$ & $c=2$, $H=1$, $T=600$; the level variation also spans $H\in\{1,\ldots,5\}$ & $30$ \\
Truth prevalence & $N\in\{10,20,30,40,60,80,120\}$, generator only & defaults, no selector run & $10$ \\
TSKI knockoff diagnostic & $c\in\{0,2\}$ & $N=20$, $H=1$, $T=600$ & $5$ \\
\bottomrule
\end{tabular}
\end{table}

\subsection{Run construction and execution}
\label{app:repro:runs}

\paragraph{Pairing across the varied axes.}
Within a run, the layout, $\boldsymbol{\Theta}$, and $E^\star$ are drawn before the latent drivers and loadings and held fixed across confounding strengths, and the positive strengths also share the latent-driver draws and the innovation noise, so they differ only through $c$, whereas the $c=0$ reference shares the layout and $\boldsymbol{\Theta}$ but uses an independent noise realization.
Different values of $N$ are independently generated systems that use the same set of run indices, not nested additions to one graph.
Across $H$, the latent-driver draws are nested at a common seed, so previously instantiated drivers keep their series, groups, loadings, and node lags while each added driver appends a newly drawn loading, and the layout and $\boldsymbol{\Theta}$ stay fixed while the observed record is regenerated.
Different values of $T$ are separately rolled-out records with a fixed layout and $\boldsymbol{\Theta}$, not prefixes of one trajectory.

\paragraph{Execution of the crossed grid.}
\label{app:repro:crossed}
The crossed grid was executed on two machines, a local workstation and a shared multi-core compute server, under one frozen configuration and one recorded per-run digest, and all $13{,}500$ method runs completed with no failed run.
\textbf{Protocol amendment.} On 14 September 2026, before any evaluation metric was inspected, the per-run wall-clock cap was raised from $7{,}200$ to $28{,}800$ seconds, together with the number of concurrent jobs, after runtime diagnostics at the largest cross-section showed that the initial cap could not be met at the longer records.
The amendment and the concurrency setting were recorded before the affected jobs were rerun.
Two runs that exceeded the original cap were quarantined with their diagnosis, a harness-level output-buffer deadlock rather than a method failure, and were rerun under the corrected harness with the same configuration and run indices.
All $13{,}500$ planned method runs subsequently completed and passed lineage and configuration validation before any metric was aggregated, each carrying digests of its record, its ground truth, its configuration, its sources, and its environment.

\section{More Experimental Results}
\label{app:moreexp}

The subsections follow the three research questions of Section~\ref{sec:experiments}, and Appendix~\ref{app:diagnostics} adds one post-hoc diagnostic outside the prespecified families.

\subsection{RQ1: Responses to latent confounding}
\label{app:rq1}

\begin{figure}[htbp]
  \centering
  \vspace{-1em}
  \includegraphics[width=\linewidth]{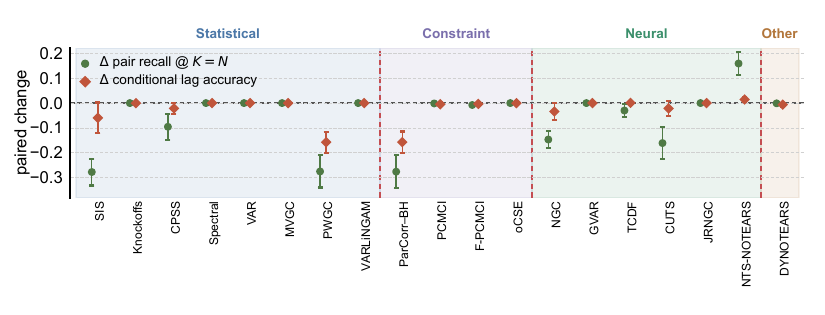}
  \vspace{-1em}
  \caption{Change from $c{=}0$ to $c{=}2$ in pair recall at $K{=}N$ and in conditional lag accuracy at $N{=}40$, with one-SD bars over $30$ runs.
  NGC: Neural Granger.}
  \label{fig:crosslayer-delta}
\end{figure}

Table~\ref{tab:pltrajectory} gives the complete pair-ranking and lag-localization trajectories behind Figure~\ref{fig:profile}a and Section~\ref{sec:exp:layers}.
Figure~\ref{fig:crosslayer-delta} gives the matched clean-to-strong changes in fixed-budget pair recall and conditional lag accuracy.
The two changes are compared each with itself because their feasible maxima differ: at $N{=}40$ the top-$K$ budget permits only $40$ selected pairs, while the $30$ instances contain $79$--$115$ true pairs, giving an average Recall@$K$ ceiling of $0.425$.
Table~\ref{tab:poleradar} gives the operating-point and error-control values behind Figure~\ref{fig:profile}b.

\begin{table}[htbp]
\centering
\caption{Pair AUPR and conditional lag accuracy across confounding strengths at $N{=}40$, $H{=}1$, and $T{=}600$, as mean $\pm$ SD over $30$ runs.
Shared-budget Recall@$N$ is the fraction of pair truth in the top $N$, a dash marks a method without a lag axis, and $^\dagger$ denotes methods evaluated in the benchmark but not included in the frozen method set of Figure~\ref{fig:profile}.}
\label{tab:pltrajectory}
\tiny
\setlength{\tabcolsep}{1.0pt}
\begin{tabular}{@{}lccccccccc@{}}
\toprule
 & \multicolumn{5}{c}{Pair ranking (P)} & \multicolumn{4}{c}{Lag localization (L)} \\
\cmidrule(lr){2-6}\cmidrule(l){7-10}
Method & $c{=}0$ & $c{=}0.5$ & $c{=}1$ & $c{=}2$ & \shortstack{Recall@$N$\\$c{=}2$} & $c{=}0$ & $c{=}0.5$ & $c{=}1$ & $c{=}2$ \\
\midrule
SIS & \pmcell{0.977}{0.028} & \pmcell{0.968}{0.033} & \pmcell{0.756}{0.074} & \pmcell{0.220}{0.065} & 0.146 & \pmcell{1.000}{0.000} & \pmcell{0.999}{0.005} & \pmcell{0.995}{0.009} & \pmcell{0.941}{0.062} \\
Knockoffs & \pmcell{1.000}{0.001} & \pmcell{1.000}{0.001} & \pmcell{0.997}{0.004} & \pmcell{0.979}{0.016} & 0.425 & \pmcell{1.000}{0.000} & \pmcell{1.000}{0.000} & \pmcell{1.000}{0.002} & \pmcell{1.000}{0.002} \\
CPSS & \pmcell{0.934}{0.030} & \pmcell{0.927}{0.032} & \pmcell{0.870}{0.042} & \pmcell{0.524}{0.083} & 0.330 & \pmcell{1.000}{0.000} & \pmcell{1.000}{0.000} & \pmcell{0.997}{0.006} & \pmcell{0.979}{0.022} \\
Spectral deconf. & \pmcell{1.000}{0.000} & \pmcell{1.000}{0.000} & \pmcell{1.000}{0.001} & \pmcell{0.996}{0.004} & 0.425 & \pmcell{1.000}{0.000} & \pmcell{1.000}{0.000} & \pmcell{1.000}{0.000} & \pmcell{1.000}{0.000} \\
ParCorr--BH & \pmcell{0.984}{0.019} & \pmcell{0.977}{0.014} & \pmcell{0.835}{0.048} & \pmcell{0.254}{0.076} & 0.149 & \pmcell{0.999}{0.004} & \pmcell{0.999}{0.003} & \pmcell{0.975}{0.018} & \pmcell{0.843}{0.042} \\
PCMCI & \pmcell{1.000}{0.000} & \pmcell{1.000}{0.001} & \pmcell{0.990}{0.007} & \pmcell{0.921}{0.022} & 0.424 & \pmcell{1.000}{0.000} & \pmcell{1.000}{0.000} & \pmcell{1.000}{0.002} & \pmcell{0.995}{0.008} \\
F-PCMCI & \pmcell{1.000}{0.002} & \pmcell{1.000}{0.000} & \pmcell{0.980}{0.009} & \pmcell{0.889}{0.027} & 0.417 & \pmcell{1.000}{0.000} & \pmcell{1.000}{0.000} & \pmcell{0.999}{0.003} & \pmcell{0.997}{0.007} \\
oCSE & \pmcell{1.000}{0.000} & \pmcell{1.000}{0.001} & \pmcell{0.998}{0.004} & \pmcell{0.984}{0.012} & 0.425 & \pmcell{1.000}{0.000} & \pmcell{1.000}{0.000} & \pmcell{1.000}{0.002} & \pmcell{1.000}{0.002} \\
VAR & \pmcell{1.000}{0.000} & \pmcell{1.000}{0.000} & \pmcell{1.000}{0.000} & \pmcell{0.998}{0.002} & 0.425 & \pmcell{1.000}{0.000} & \pmcell{1.000}{0.000} & \pmcell{1.000}{0.000} & \pmcell{1.000}{0.000} \\
MVGC & \pmcell{1.000}{0.000} & \pmcell{1.000}{0.000} & \pmcell{1.000}{0.001} & \pmcell{0.996}{0.003} & 0.425 & \pmcell{1.000}{0.000} & \pmcell{1.000}{0.000} & \pmcell{1.000}{0.000} & \pmcell{1.000}{0.000} \\
PWGC & \pmcell{0.983}{0.020} & \pmcell{0.978}{0.014} & \pmcell{0.852}{0.040} & \pmcell{0.264}{0.070} & 0.150 & \pmcell{0.999}{0.004} & \pmcell{0.999}{0.003} & \pmcell{0.975}{0.018} & \pmcell{0.842}{0.043} \\
VARLiNGAM & \pmcell{1.000}{0.000} & \pmcell{1.000}{0.000} & \pmcell{1.000}{0.000} & \pmcell{0.998}{0.002} & 0.425 & \pmcell{1.000}{0.000} & \pmcell{1.000}{0.000} & \pmcell{1.000}{0.000} & \pmcell{1.000}{0.000} \\
Neural Granger & \pmcell{0.536}{0.044} & \pmcell{0.525}{0.039} & \pmcell{0.476}{0.038} & \pmcell{0.316}{0.040} & 0.227 & \pmcell{0.988}{0.015} & \pmcell{0.984}{0.021} & \pmcell{0.982}{0.023} & \pmcell{0.954}{0.040} \\
GVAR & \pmcell{1.000}{0.001} & \pmcell{0.999}{0.001} & \pmcell{0.999}{0.002} & \pmcell{0.993}{0.005} & 0.425 & \pmcell{1.000}{0.000} & \pmcell{1.000}{0.000} & \pmcell{1.000}{0.000} & \pmcell{1.000}{0.000} \\
TCDF & \pmcell{0.796}{0.070} & \pmcell{0.795}{0.065} & \pmcell{0.743}{0.068} & \pmcell{0.656}{0.073} & 0.374 & \pmcell{0.999}{0.004} & \pmcell{1.000}{0.000} & \pmcell{0.999}{0.003} & \pmcell{1.000}{0.000} \\
CUTS+ & \pmcell{0.988}{0.011} & \pmcell{0.981}{0.011} & \pmcell{0.951}{0.018} & \pmcell{0.748}{0.072} & 0.382 & -- & -- & -- & -- \\
CUTS & \pmcell{0.891}{0.034} & \pmcell{0.866}{0.035} & \pmcell{0.716}{0.049} & \pmcell{0.399}{0.069} & 0.259 & \pmcell{0.999}{0.005} & \pmcell{0.998}{0.007} & \pmcell{0.995}{0.014} & \pmcell{0.978}{0.030} \\
NTS-NOTEARS & \pmcell{0.484}{0.084} & \pmcell{0.501}{0.078} & \pmcell{0.603}{0.083} & \pmcell{0.880}{0.053} & 0.398 & \pmcell{0.985}{0.010} & \pmcell{0.980}{0.016} & \pmcell{0.984}{0.011} & \pmcell{0.999}{0.003} \\
DYNOTEARS & \pmcell{1.000}{0.000} & \pmcell{0.999}{0.003} & \pmcell{0.987}{0.012} & \pmcell{0.908}{0.037} & 0.424 & \pmcell{1.000}{0.000} & \pmcell{1.000}{0.000} & \pmcell{0.999}{0.003} & \pmcell{0.994}{0.008} \\
TSCI & \pmcell{0.223}{0.042} & \pmcell{0.233}{0.044} & \pmcell{0.211}{0.039} & \pmcell{0.116}{0.023} & 0.076 & -- & -- & -- & -- \\
\midrule
JRNGC$^\dagger$ & \pmcell{1.000}{0.000} & \pmcell{1.000}{0.001} & \pmcell{0.999}{0.002} & \pmcell{0.993}{0.006} & 0.425 & \pmcell{1.000}{0.000} & \pmcell{1.000}{0.000} & \pmcell{1.000}{0.000} & \pmcell{1.000}{0.000} \\
Neural Granger (cLSTM)$^\dagger$ & \pmcell{0.133}{0.026} & \pmcell{0.134}{0.024} & \pmcell{0.126}{0.023} & \pmcell{0.097}{0.016} & 0.059 & -- & -- & -- & -- \\
\bottomrule
\end{tabular}

\end{table}

\begin{table}[htbp]
  \centering
  \fullwidthtabular
  \caption{Reported-set O-layer and E-layer values behind Figure~\ref{fig:profile}b at $c{=}2$, as mean $\pm$ SD over $30$ runs, with the O-layer columns evaluated at each method's reported selected set rather than the shared budget.
  The \textsc{p} and \textsc{l} spokes are the $c{=}2$ columns of Table~\ref{tab:pltrajectory}.}
  \label{tab:poleradar}
  \scriptsize
  \setlength{\tabcolsep}{4pt}
  \begin{tabular}{@{}lccccc@{}}
\toprule
Selector & \textsc{o} precision & \textsc{o} recall & \textsc{o} pair F1 & \textsc{e} power & \textsc{e} $1-$FDP \\
\midrule
SIS & 0.304 {\tiny$\pm$ 0.092} & 0.182 {\tiny$\pm$ 0.048} & 0.227 {\tiny$\pm$ 0.062} & 0.171 {\tiny$\pm$ 0.047} & 0.291 {\tiny$\pm$ 0.082} \\
Knockoffs & 0.622 {\tiny$\pm$ 0.124} & 0.984 {\tiny$\pm$ 0.016} & 0.755 {\tiny$\pm$ 0.102} & 0.981 {\tiny$\pm$ 0.016} & 0.642 {\tiny$\pm$ 0.121} \\
CPSS & 0.588 {\tiny$\pm$ 0.091} & 0.471 {\tiny$\pm$ 0.066} & 0.521 {\tiny$\pm$ 0.071} & 0.450 {\tiny$\pm$ 0.058} & 0.594 {\tiny$\pm$ 0.088} \\
Spectral deconf. & 0.786 {\tiny$\pm$ 0.100} & 0.996 {\tiny$\pm$ 0.005} & 0.875 {\tiny$\pm$ 0.068} & 0.996 {\tiny$\pm$ 0.005} & 0.800 {\tiny$\pm$ 0.095} \\
ParCorr--BH & 0.072 {\tiny$\pm$ 0.008} & 0.981 {\tiny$\pm$ 0.014} & 0.133 {\tiny$\pm$ 0.013} & 0.928 {\tiny$\pm$ 0.028} & 0.050 {\tiny$\pm$ 0.006} \\
\bottomrule
\end{tabular}

\end{table}

Lag credit is conditional on the evaluated pair set $Q_L$, the reported selected pairs when a set is available and the shared top-$K$ pair set otherwise, so its denominator differs by method: SIS $17.3$, Knockoffs $93.5$, CPSS $44.5$, Spectral deconf. $94.6$, ParCorr--BH $93.1$ true directed pairs in the evaluated set per run on average.
For reference, the finite-universe random-ranking average precision for \textsc{p} pair AUPR is $0.0651$, and the \textsc{e}-layer target is $1-q=0.9$; these are metric-specific references rather than radar-wide baselines.

\paragraph{Population-level coefficients.}
\label{app:population}
To relate the ranking split to the generator, we compute the exact stationary autocovariances of the $30$ RQ1 instances ($N{=}40$, $H{=}1$) and the lagged regression coefficients they imply, without sampling noise.
Table~\ref{tab:population-coef} compares the coefficients on non-edges with those on true edges.
In pairwise regressions, the 95th percentile on non-edges first exceeds the 5th percentile on true edges at $c{=}1$, and more than half of the non-edges exceed that percentile at $c{=}2$.
In the full-conditional regression, even the largest non-edge coefficient stays below it at every evaluated $c$.

\paragraph{Shared versus private latent forcing.}
Table~\ref{tab:shared-private} reports a prespecified control at the RQ1 setting that keeps the law of the latent forcing but removes its sharing across variables.
Table~\ref{tab:forcing-resources} extends this control across both resource axes: for spectral deconfounding and Knockoffs, private AR(1) forcing retains $53$--$71\%$ of the change under shared forcing, whereas variance-matched temporally independent private forcing stays close to the clean reference.

\begin{table}[htbp]
  \centering
  \caption{Shared versus private latent forcing at $N{=}40$, $H{=}1$, $T{=}600$, and $c{=}2$, with means and SD over $30$ runs.
  Private forcing replaces the shared latent term with independent per-variable processes of the same law.
  The comparison is descriptive and carries no verdict, and its clean arm shares a noise realization with the forced arms, so it is not comparable cell by cell with the main-text $c{=}0$ reference.}
  \label{tab:shared-private}
  \scriptsize
  \setlength{\tabcolsep}{3pt}
  \begin{tabular}{@{}lrrrrrr@{}}
    \toprule
    & \multicolumn{3}{c}{Pair AUPR} & \multicolumn{3}{c}{Realized FDP} \\
    \cmidrule(lr){2-4}\cmidrule(l){5-7}
    Method & Clean & Shared & Private & Clean & Shared & Private \\
    \midrule
    Spectral deconfounding & \pmcell{1.000}{0.000} & \pmcell{0.996}{0.003} & \pmcell{1.000}{0.000} & \pmcell{0.030}{0.017} & \pmcell{0.204}{0.090} & \pmcell{0.272}{0.027} \\
    Knockoffs & \pmcell{0.999}{0.003} & \pmcell{0.981}{0.011} & \pmcell{0.999}{0.002} & \pmcell{0.095}{0.041} & \pmcell{0.381}{0.134} & \pmcell{0.333}{0.045} \\
    SIS & \pmcell{0.978}{0.023} & \pmcell{0.238}{0.054} & \pmcell{0.952}{0.055} & \pmcell{0.015}{0.038} & \pmcell{0.693}{0.068} & \pmcell{0.139}{0.086} \\
    NTS-NOTEARS & \pmcell{0.470}{0.070} & \pmcell{0.875}{0.051} & \pmcell{0.501}{0.088} & \pmcell{0.868}{0.020} & \pmcell{0.486}{0.090} & \pmcell{0.859}{0.024} \\
    \bottomrule
  \end{tabular}
\end{table}

\begin{table}[htbp]
  \centering
  \caption{Mean realized FDP along both resource axes at $H{=}1$ and $c{=}2$ for clean data and for shared, private AR(1), and variance-matched temporally independent latent forcing.}
  \label{tab:forcing-resources}
  \scriptsize
  \setlength{\tabcolsep}{3pt}
  \begin{tabular}{@{}llccccccc@{}}
\toprule
& & \multicolumn{4}{c}{$N$ at $T{=}600$} & \multicolumn{3}{c}{$T$ at $N{=}20$} \\
\cmidrule(lr){3-6}\cmidrule(l){7-9}
Method & Forcing & $20$ & $40$ & $80$ & $120$ & $300$ & $1200$ & $4000$ \\
\midrule
Spectral deconfounding & Clean & 0.034 & 0.033 & 0.015 & 0.014 & 0.032 & 0.046 & 0.054 \\
 & Shared & 0.533 & 0.222 & 0.045 & 0.023 & 0.303 & 0.710 & 0.851 \\
 & Private AR(1) & 0.426 & 0.271 & 0.129 & 0.084 & 0.336 & 0.504 & 0.630 \\
 & Private, temporally independent & 0.048 & 0.031 & 0.013 & 0.012 & 0.037 & 0.049 & 0.048 \\
\addlinespace
Knockoffs & Clean & 0.082 & 0.093 & 0.096 & 0.089 & 0.087 & 0.075 & 0.103 \\
 & Shared & 0.686 & 0.357 & 0.161 & 0.109 & 0.501 & 0.785 & 0.875 \\
 & Private AR(1) & 0.466 & 0.330 & 0.222 & 0.159 & 0.386 & 0.531 & 0.651 \\
 & Private, temporally independent & 0.088 & 0.089 & 0.094 & 0.093 & 0.085 & 0.097 & 0.080 \\
\addlinespace
CPSS & Clean & 0.052 & 0.005 & 0.002 & 0.000 & 0.061 & 0.053 & 0.052 \\
 & Shared & 0.616 & 0.430 & 0.251 & 0.286 & 0.572 & 0.649 & 0.669 \\
 & Private AR(1) & 0.397 & 0.209 & 0.069 & 0.065 & 0.363 & 0.430 & 0.494 \\
 & Private, temporally independent & 0.046 & 0.010 & 0.001 & 0.000 & 0.053 & 0.057 & 0.047 \\
\bottomrule
\end{tabular}

\end{table}

\begin{table}[htbp]
  \centering
  \caption{Absolute population lagged coefficients on non-edges and true edges by confounding strength $c$.
  Pct.: percentile. Non-edges above: share of non-edges whose pairwise coefficient exceeds the true-edge 5th percentile.}
  \label{tab:population-coef}
  \scriptsize
  \begin{tabular}{@{}lccccc@{}}
\toprule
& \multicolumn{3}{c}{Pairwise regression} & \multicolumn{2}{c}{Full-conditional regression} \\
\cmidrule(lr){2-4}\cmidrule(l){5-6}
$c$ & Non-edge 95th pct. & True-edge 5th pct. & Non-edges above (\%) & Non-edge max & True-edge 5th pct. \\
\midrule
$0$ & 0.068 & 0.251 & 0.0 & $<\!0.001$ & 0.258 \\
$0.5$ & 0.087 & 0.235 & 0.1 & 0.054 & 0.257 \\
$1$ & 0.182 & 0.179 & 5.4 & 0.095 & 0.255 \\
$2$ & 0.395 & 0.082 & 55.6 & 0.121 & 0.254 \\
\bottomrule
\end{tabular}

\end{table}

\subsection{RQ2: Resource-dependent error-control recovery}
\label{app:rq2}

\begin{figure}[htbp]
  \centering
  \vspace{-1em}
  \includegraphics[width=\linewidth]{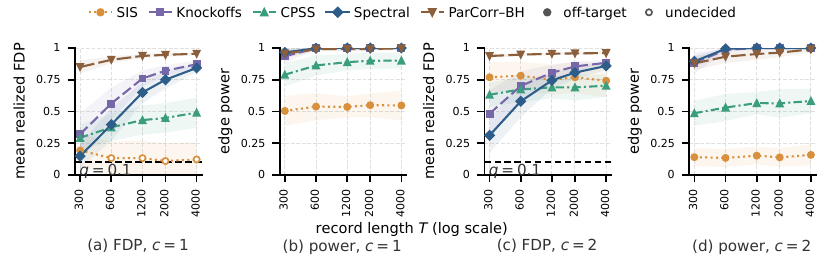}
  \vspace{-1em}
  \caption{Record-length trajectories at $N{=}20$ and $H{=}1$, with (a,c) mean realized FDP and (b,d) edge power at $c{=}1$ and $c{=}2$, and one-SD bands over $30$ runs.
  Filled markers denote off-target cells and hollow markers undecided cells.}
  \label{fig:taxis}
\end{figure}

Figure~\ref{fig:taxis} retains every evaluated record length at $c{=}1$ and $c{=}2$ behind the endpoint view of Figure~\ref{fig:resource-endpoints}b, and marks the frozen record-length classification on each FDP point.

\paragraph{Loading breadth and record length.}
Table~\ref{tab:loading-record} reports a prespecified control at $N{=}20$ that repeats the record-length comparison with the latent driver loading on all, half, or a quarter of the observed variables.
Since each driven variable keeps the same loading law, breadth and total latent energy change together, and this control does not separate them.

\begin{table}[htbp]
  \centering
  \caption{Change in mean realized FDP from $T{=}300$ to $T{=}4000$ at $N{=}20$, $H{=}1$, and $c{=}2$ under full, half, and quarter loading, with paired $95\%$ intervals over $60$ seeds.
  The comparison is descriptive and carries no verdict.}
  \label{tab:loading-record}
  \scriptsize
  \begin{tabular}{@{}lrrr@{}}
    \toprule
    Method & Full & Half & Quarter \\
    \midrule
    Spectral deconfounding & $+0.523$ {\tiny[0.488, 0.557]} & $+0.332$ {\tiny[0.300, 0.365]} & $+0.244$ {\tiny[0.223, 0.265]} \\
    Knockoffs & $+0.374$ {\tiny[0.336, 0.411]} & $+0.255$ {\tiny[0.226, 0.284]} & $+0.225$ {\tiny[0.204, 0.246]} \\
    \bottomrule
  \end{tabular}
\end{table}

\paragraph{Matched operating points along record length.}
We reanalyzed the existing record-length runs at $N{=}20$ and $c{=}2$, ranking each method's lagged edges by its own evidence and scoring either the top $|E^\star|$ edges or the smallest set that reaches edge power $0.9$ (Table~\ref{tab:matched-operating}).
At a fixed selection size or edge power, FDP falls from $T{=}300$ to $T{=}4000$ for spectral deconfounding and Knockoffs, whereas the FDP of the reported set rises, so the divergence arises at the selection stage.

\begin{table}[htbp]
  \centering
  \caption{Mean realized FDP at $N{=}20$, $H{=}1$, and $c{=}2$ for the top $|E^\star|$ lagged edges, the smallest set reaching edge power $0.9$, and the reported set.}
  \label{tab:matched-operating}
  \scriptsize
  \setlength{\tabcolsep}{4pt}
  \begin{tabular}{@{}lcccccc@{}}
\toprule
& \multicolumn{2}{c}{Same number of edges} & \multicolumn{2}{c}{Edge power $0.9$} & \multicolumn{2}{c}{Reported set} \\
\cmidrule(lr){2-3}\cmidrule(lr){4-5}\cmidrule(l){6-7}
Method & $T{=}300$ & $T{=}4000$ & $T{=}300$ & $T{=}4000$ & $T{=}300$ & $T{=}4000$ \\
\midrule
Spectral deconfounding & 0.170 & 0.017 & 0.311 & 0.001 & 0.311 & 0.858 \\
Knockoffs & 0.242 & 0.019 & 0.525 & 0.005 & 0.482 & 0.883 \\
\bottomrule
\end{tabular}

\end{table}

\begin{figure}[htbp]
  \centering
  \vspace{-1em}
  \includegraphics[width=\linewidth]{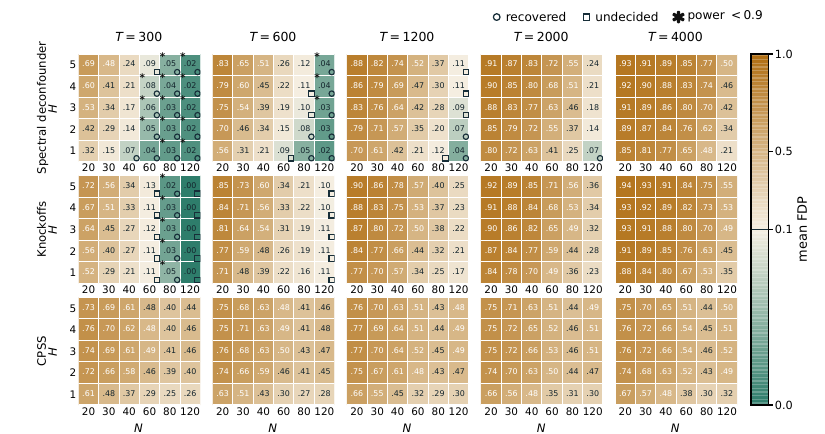}
  \vspace{-1em}
  \caption{Mean realized FDP and frozen classification on the crossed grid at $c{=}2$, with selectors as rows, record lengths as columns, and the $(N,H)$ grid in each panel.
  Symbols mark recovered and undecided cells, unmarked cells are off-target, and a star marks a recovered cell whose mean edge power is below $0.9$.}
  \label{fig:nht-allsel-grid}
\end{figure}

\paragraph{Crossed-grid family.}
Table~\ref{tab:nht-thresholds} gives $N^\star(H,T)$ or its status for the three classified selectors in the crossed-grid family at $c{=}2$, and Figure~\ref{fig:nht-allsel-grid} is its cell-level record, with $30$ runs in each of the $150$ cells per selector.
A cell marked $>\!120$ is right-censored: every evaluated cross-section was tested and rejected above $q$, so a threshold, if one exists, lies past the grid.
A cell marked unresolved makes no such statement, because the cell that would carry the threshold is one the test could not decide.
At $T{=}300$, the Knockoffs $N{=}80$ cells are recovered, but the $N{=}120$ cells are undecided, so no scalar threshold is reported.
The recovered $N{=}80$ cells have mean FDP $0.023$ to $0.049$ and mean power $0.34$ to $0.73$.
The undecided $N{=}120$ cells print a mean FDP of $0.00$ in Figure~\ref{fig:nht-allsel-grid} because the screen selects on average $0.8$ to $7.3$ lagged edges per run at mean power below $0.01$ and every run has zero FDP, so the $t$ statistic is undefined and the amended rule of Appendix~\ref{app:classification} leaves these cells undecided.

\paragraph{Two families at the shared record length.}
The crossed-grid family re-measures $T{=}600$, where the earlier $(N,H)$ family of Table~\ref{tab:scorecard} was classified, with an independent set of runs.
The two are classified as disjoint families under one rule and are never pooled, with one $30$-cell Holm family per selector in the earlier family and one $150$-cell family per selector in the crossed-grid family.
The two agree on $88$ of the $90$ cells.
Both cells on which the two disagree are for spectral deconfounding at $N{=}80$, at $H{=}3$ and $H{=}4$, and both move toward undecided rather than reversing a verdict.
Only the first moves a threshold, from $N^\star{=}80$ to $N^\star{=}120$ at $H{=}3$.
One further difference is a property of the correction rather than of the data.
To isolate that effect we reclassify the crossed-grid $T{=}600$ runs under both a $30$-cell and a $150$-cell Holm family, holding the run-level values fixed.
Those same runs classify spectral deconfounding at $N{=}60$ and $H{=}1$ as recovered inside the $30$-cell family and as undecided inside the five times wider $150$-cell family, at an unchanged mean FDP of $0.087$, and that single cell is why $N^\star$ at $H{=}1$ and $T{=}600$ is $60$ under the earlier family and $80$ in Table~\ref{tab:nht-thresholds}.
Neither number is wrong, and a threshold read across the two must name the correction it belongs to.

\paragraph{Sensitivity of the thresholds.}
Table~\ref{tab:threshold-sensitivity} reports post hoc sensitivity analyses of the crossed-grid classification, which do not replace Table~\ref{tab:nht-thresholds}.
Replacing the $t$-test with a Wilcoxon signed-rank test or a studentized bootstrap changes no verdict or threshold, whereas narrowing the Holm family to each record length or using Benjamini--Hochberg moves only the threshold at $H{=}1$ and $T{=}600$, from $N^\star{=}80$ to $60$.
In the threshold-only family, the original $30$ runs leave all $13$ thresholds unchanged, whereas $60$ runs move only that threshold from $80$ to $60$.
Benjamini--Hochberg also resolves five slices that the Holm rule leaves unresolved, one at $N^\star{=}120$ and four as right-censored.

\begin{table}[htbp]
  \centering
  \fullwidthtabular
  \caption{$N^\star(H,T)$ of the three classified selectors on the crossed grid at $c{=}2$, with rows collapsed where thresholds coincide across $H$.
  A threshold is right-censored at $>\!120$ only when every evaluated cross-section is classified off-target, and unresolved when the frontier cell is undecided.
  Withheld marks a recovered cell followed by a non-recovered one, so no scalar threshold is reported.}
  \label{tab:nht-thresholds}
  \scriptsize
  \setlength{\tabcolsep}{5pt}
  \begin{tabular}{@{}llccccc@{}}
\toprule
Selector & $H$ & $T{=}300$ & $600$ & $1200$ & $2000$ & $4000$ \\
\midrule
Spectral deconfounding & 1 & 40 & 80 & 120 & 120 & $>\!120$ \\
 & 2 & 60 & 80 & 120 & $>\!120$ & $>\!120$ \\
 & 3 & 60 & 120 & unres. & $>\!120$ & $>\!120$ \\
 & 4 & 60 & 120 & unres. & $>\!120$ & $>\!120$ \\
 & 5 & 80 & 120 & unres. & $>\!120$ & $>\!120$ \\
\midrule
Knockoffs screen & 1--5 & withheld & unres. & $>\!120$ & $>\!120$ & $>\!120$ \\
\midrule
CPSS & 1--5 & $>\!120$ & $>\!120$ & $>\!120$ & $>\!120$ & $>\!120$ \\
\bottomrule
\end{tabular}

\end{table}

\paragraph{Nested cross-section.}
Table~\ref{tab:nested-core} holds a core system of $20$ observed variables and its direct edges fixed and observes $N-20$ additional variables that receive edges from the core and load on the same latent driver but send no edge into it, so the core targets keep the same truth at every $N$.
FDP and power are computed on the edges into the core targets.

\begin{table}[htbp]
  \centering
  \caption{Mean realized FDP\,/\,edge power on the fixed-core targets in the nested cross-section at $H{=}1$, $c{=}2$, and $T{=}600$.}
  \label{tab:nested-core}
  \scriptsize
  \setlength{\tabcolsep}{4pt}
  \begin{tabular}{@{}lcccc@{}}
\toprule
Method & $N{=}20$ & $N{=}40$ & $N{=}80$ & $N{=}120$ \\
\midrule
Spectral deconfounding & 0.533\,/\,1.00 & 0.239\,/\,0.99 & 0.120\,/\,0.99 & 0.094\,/\,0.98 \\
Knockoffs & 0.686\,/\,0.98 & 0.464\,/\,0.97 & 0.479\,/\,0.94 & 0.501\,/\,0.90 \\
CPSS & 0.616\,/\,0.57 & 0.580\,/\,0.52 & 0.558\,/\,0.50 & 0.542\,/\,0.50 \\
SIS & 0.679\,/\,0.18 & 0.825\,/\,0.19 & 0.876\,/\,0.26 & 0.897\,/\,0.30 \\
\bottomrule
\end{tabular}

\end{table}

\begin{table}[htbp]
  \centering
  \caption{Changes in crossed-grid cell verdicts and slice thresholds at $c{=}2$ relative to Table~\ref{tab:nht-thresholds} under alternative tests, multiplicity families, and doubled runs.
  The last two rows classify only the $26$ cells at and below the $13$ numeric spectral-deconfounding thresholds, in a Holm family of their own.}
  \label{tab:threshold-sensitivity}
  \scriptsize
  \begin{tabular}{@{}llcc@{}}
\toprule
Variation & Runs per cell & Cell verdicts changed & Slice thresholds changed \\
\midrule
Wilcoxon signed-rank test & $30$ & $0$ of $450$ & $0$ of $75$ \\
Studentized bootstrap & $30$ & $0$ of $450$ & $0$ of $75$ \\
Holm within each record length & $30$ & $1$ of $450$ & $1$ of $75$ \\
Benjamini--Hochberg & $30$ & $9$ of $450$ & $6$ of $75$ \\
Original runs, threshold cells only & $30$ & -- & $0$ of $13$ \\
Doubled runs, threshold cells only & $60$ & -- & $1$ of $13$ \\
\bottomrule
\end{tabular}

\end{table}

\subsection{RQ3: Recovery regimes and boundaries}
\label{app:rq3}

\paragraph{Number of latent drivers.}
Thresholds across driver counts are given for the crossed-grid family in Table~\ref{tab:nht-thresholds} and for the earlier $(N,H)$ family in Table~\ref{tab:scorecard}.
The outward shift of $N^\star$ as $H$ increases is qualitatively consistent with pervasive-confounding theory~\citep{SpectralDeconfounding2020}, but the benchmark uses autoregressive designs in a different dimensional regime, so it is an empirical pattern rather than an extension of that guarantee.
Table~\ref{tab:energy-normalized} repeats the earlier $(N,H)$ grid at $T{=}600$ with each variable's loadings rescaled so that its latent forcing variance equals its $H{=}1$ value, classified as a separate family of the same width.
Knockoffs is right-censored at every $H$ in this family, and CPSS is right-censored or unresolved.

\begin{table}[htbp]
  \centering
  \caption{Spectral-deconfounding recovery threshold $N^\star$ across driver count at $c{=}2$ and $T{=}600$, under benchmark and energy-normalized loadings.}
  \label{tab:energy-normalized}
  \scriptsize
  \begin{tabular}{@{}lccccc@{}}
\toprule
Latent loadings & $H{=}1$ & $H{=}2$ & $H{=}3$ & $H{=}4$ & $H{=}5$ \\
\midrule
Benchmark (earlier $(N,H)$ family) & 60 & 80 & 80 & 120 & 120 \\
Energy-normalized & 60 & 80 & 120 & 120 & 120 \\
\bottomrule
\end{tabular}

\end{table}

\paragraph{Selector dependence.}
Table~\ref{tab:scorecard} is the cell-level authority for the earlier $(N,H)$ family at $T{=}600$, whose $H{=}1$ threshold is the headline row of Table~\ref{tab:persistence}.
The classified block contains the prespecified three-selector family; SIS and ParCorr--BH are descriptive additions and receive neither a verdict nor a threshold.
Power is printed with FDP because low FDP obtained by selecting little is not equivalent to useful recovery.

\paragraph{Boundary sensitivity.}
Table~\ref{tab:variations} gives the cell-level evidence behind the sensitivity rows of Table~\ref{tab:persistence}.
The headline loading is omitted from Table~\ref{tab:variations} because it repeats Table~\ref{tab:scorecard}.
The Holm families are one per selector over the loading-by-$N$ cells ($18$, including the omitted headline loading), one per selector over the lag-by-$N$ cells ($12$), and one per selector and level over the $(N,H)$ grid ($30$, of which the $H{=}1$ rows are shown).
The recovered Knockoff cell at $L=3,N=120$ has only moderate power ($0.567$), so this isolated recovery should not be read as evidence that enlarging the candidate set improves calibration.

\paragraph{Edge prevalence.}
Because the candidate universe grows as $N^2L$ and systems at different $N$ are generated separately, a change in edge prevalence could in principle alter selection difficulty without any change in estimability.
Instantiating the generator alone at the headline configuration, with no selector run, over $10$ runs, the candidate set and the direct-edge truth grow together, so the prevalence $|E^\star|/|\mathcal{C}|$ stays within $0.030$ to $0.033$ from $N{=}10$ to $N{=}120$ against a roughly twentyfold fall in Spectral realized FDP over the same range.
This control is descriptive and receives no verdict.
It bounds one explanation and no other, since the layout, the absolute edge count, the degree distribution, and the loading breadth all change with $N$ as well.

\begin{table}[htbp]
  \centering
  \fullwidthtabular
  \caption{Mean realized FDP\,/\,edge power over $30$ runs for the earlier $(N,H)$ family at $c{=}2$ and $T{=}600$.
  Fills give the classifier verdict (green recovered, orange off-target, grey undecided), and the last column gives $N_M^\star(H)$ for the classified selectors only.
  The descriptive rows are not classified.}
  \label{tab:scorecard}
  \scriptsize
  \setlength{\tabcolsep}{3pt}
\begin{tabular}{@{}llrrrrrrl@{}}
\toprule
Selector & $H$ & $N{=}20$ & $N{=}30$ & $N{=}40$ & $N{=}60$ & $N{=}80$ & $N{=}120$ & $N^\star_M(H)$ \\
\midrule
\multicolumn{9}{@{}l}{\emph{Pre-specified classification family}} \\
\midrule
Knockoff & 1 & \cellcolor{vofftarget}0.70/0.99 & \cellcolor{vofftarget}0.51/0.98 & \cellcolor{vofftarget}0.36/0.98 & \cellcolor{vofftarget}0.22/0.97 & \cellcolor{vofftarget}0.17/0.96 & \cellcolor{vundecided}0.10/0.90 & unresolved \\
 & 2 & \cellcolor{vofftarget}0.78/0.97 & \cellcolor{vofftarget}0.60/0.96 & \cellcolor{vofftarget}0.48/0.96 & \cellcolor{vofftarget}0.24/0.95 & \cellcolor{vofftarget}0.18/0.93 & \cellcolor{vundecided}0.11/0.85 & unresolved \\
 & 3 & \cellcolor{vofftarget}0.80/0.96 & \cellcolor{vofftarget}0.68/0.95 & \cellcolor{vofftarget}0.52/0.94 & \cellcolor{vofftarget}0.29/0.93 & \cellcolor{vofftarget}0.20/0.91 & \cellcolor{vundecided}0.10/0.79 & unresolved \\
 & 4 & \cellcolor{vofftarget}0.83/0.96 & \cellcolor{vofftarget}0.71/0.93 & \cellcolor{vofftarget}0.57/0.93 & \cellcolor{vofftarget}0.33/0.91 & \cellcolor{vofftarget}0.21/0.88 & \cellcolor{vundecided}0.10/0.75 & unresolved \\
 & 5 & \cellcolor{vofftarget}0.86/0.94 & \cellcolor{vofftarget}0.74/0.91 & \cellcolor{vofftarget}0.60/0.90 & \cellcolor{vofftarget}0.34/0.89 & \cellcolor{vofftarget}0.21/0.84 & \cellcolor{vundecided}0.10/0.71 & unresolved \\
\midrule
Spectral & 1 & \cellcolor{vofftarget}0.58/0.99 & \cellcolor{vofftarget}0.35/1.00 & \cellcolor{vofftarget}0.20/1.00 & \cellcolor{vrecovered}0.08/1.00 & \cellcolor{vrecovered}0.05/0.99 & \cellcolor{vrecovered}0.02/0.96 & 60 \\
 & 2 & \cellcolor{vofftarget}0.68/0.98 & \cellcolor{vofftarget}0.46/0.98 & \cellcolor{vofftarget}0.34/0.98 & \cellcolor{vofftarget}0.14/0.99 & \cellcolor{vrecovered}0.07/0.98 & \cellcolor{vrecovered}0.03/0.93 & 80 \\
 & 3 & \cellcolor{vofftarget}0.74/0.96 & \cellcolor{vofftarget}0.55/0.97 & \cellcolor{vofftarget}0.40/0.97 & \cellcolor{vofftarget}0.19/0.97 & \cellcolor{vrecovered}0.09/0.96 & \cellcolor{vrecovered}0.03/0.88 & 80 \\
 & 4 & \cellcolor{vofftarget}0.78/0.95 & \cellcolor{vofftarget}0.62/0.95 & \cellcolor{vofftarget}0.46/0.96 & \cellcolor{vofftarget}0.22/0.97 & \cellcolor{vofftarget}0.12/0.94 & \cellcolor{vrecovered}0.03/0.84 & 120 \\
 & 5 & \cellcolor{vofftarget}0.83/0.94 & \cellcolor{vofftarget}0.66/0.93 & \cellcolor{vofftarget}0.53/0.94 & \cellcolor{vofftarget}0.26/0.95 & \cellcolor{vofftarget}0.12/0.92 & \cellcolor{vrecovered}0.04/0.80 & 120 \\
\midrule
CPSS & 1 & \cellcolor{vofftarget}0.67/0.53 & \cellcolor{vofftarget}0.53/0.48 & \cellcolor{vofftarget}0.41/0.45 & \cellcolor{vofftarget}0.29/0.38 & \cellcolor{vofftarget}0.26/0.30 & \cellcolor{vofftarget}0.29/0.18 & $>$120 \\
 & 2 & \cellcolor{vofftarget}0.76/0.45 & \cellcolor{vofftarget}0.67/0.38 & \cellcolor{vofftarget}0.59/0.34 & \cellcolor{vofftarget}0.45/0.31 & \cellcolor{vofftarget}0.42/0.25 & \cellcolor{vofftarget}0.47/0.14 & $>$120 \\
 & 3 & \cellcolor{vofftarget}0.78/0.41 & \cellcolor{vofftarget}0.70/0.36 & \cellcolor{vofftarget}0.62/0.32 & \cellcolor{vofftarget}0.48/0.30 & \cellcolor{vofftarget}0.44/0.24 & \cellcolor{vofftarget}0.50/0.13 & $>$120 \\
 & 4 & \cellcolor{vofftarget}0.78/0.40 & \cellcolor{vofftarget}0.70/0.37 & \cellcolor{vofftarget}0.62/0.33 & \cellcolor{vofftarget}0.49/0.30 & \cellcolor{vofftarget}0.43/0.24 & \cellcolor{vofftarget}0.51/0.13 & $>$120 \\
 & 5 & \cellcolor{vofftarget}0.77/0.43 & \cellcolor{vofftarget}0.69/0.39 & \cellcolor{vofftarget}0.60/0.35 & \cellcolor{vofftarget}0.48/0.31 & \cellcolor{vofftarget}0.42/0.25 & \cellcolor{vofftarget}0.50/0.14 & $>$120 \\
\midrule
\multicolumn{9}{@{}l}{\emph{Additional descriptive comparisons}} \\
\midrule
SIS & 1 & 0.78/0.13 & 0.73/0.16 & 0.71/0.17 & 0.67/0.20 & 0.68/0.20 & 0.77/0.14 & \emph{Not classified} \\
 & 2 & 0.77/0.14 & 0.75/0.15 & 0.72/0.16 & 0.66/0.20 & 0.68/0.19 & 0.77/0.14 & \emph{Not classified} \\
 & 3 & 0.76/0.14 & 0.72/0.17 & 0.70/0.17 & 0.65/0.21 & 0.67/0.20 & 0.75/0.16 & \emph{Not classified} \\
 & 4 & 0.71/0.17 & 0.71/0.17 & 0.67/0.19 & 0.62/0.23 & 0.64/0.22 & 0.73/0.17 & \emph{Not classified} \\
 & 5 & 0.70/0.18 & 0.68/0.19 & 0.63/0.21 & 0.60/0.24 & 0.61/0.24 & 0.71/0.18 & \emph{Not classified} \\
\midrule
ParCorr--BH & 1 & 0.95/0.93 & 0.95/0.93 & 0.95/0.93 & 0.95/0.93 & 0.95/0.92 & 0.96/0.88 & \emph{Not classified} \\
 & 2 & 0.95/0.92 & 0.95/0.92 & 0.95/0.92 & 0.95/0.93 & 0.95/0.92 & 0.96/0.88 & \emph{Not classified} \\
 & 3 & 0.94/0.91 & 0.95/0.93 & 0.95/0.93 & 0.95/0.93 & 0.95/0.92 & 0.95/0.88 & \emph{Not classified} \\
 & 4 & 0.94/0.92 & 0.94/0.93 & 0.95/0.93 & 0.95/0.93 & 0.95/0.92 & 0.95/0.89 & \emph{Not classified} \\
 & 5 & 0.94/0.93 & 0.94/0.93 & 0.94/0.93 & 0.95/0.93 & 0.95/0.92 & 0.95/0.89 & \emph{Not classified} \\
\bottomrule
\end{tabular}

\end{table}

\begin{table}[htbp]
\centering
\caption{Prespecified variations of loading breadth, maximum lag, and matched level $q_M{=}q$ at $H{=}1$, $c{=}2$, and $T{=}600$, over $30$ runs.
  In the level variation the selector's native target and the benchmark reference level move together, so each cell is tested against its own level.
  Maximum-lag variations regenerate the benchmark under each $L$ rather than only widening the evaluator's candidate universe.
The $95\%$ CI is descriptive and does not determine the verdict.}
\label{tab:variations}
\scriptsize
\setlength{\tabcolsep}{4pt}
\begin{tabular}{@{}llrrclr@{}}
\toprule
Selector & Setting & $N$ & mean FDP & 95\% CI & verdict & power \\
\midrule
\multicolumn{7}{@{}l}{\textbf{Loading breadth (fraction of nodes reached)}} \\
Spectral & 0.25 & 20 & 0.294 & $[0.267, 0.322]$ & off-target & 0.993 \\
 &  & 30 & 0.248 & $[0.225, 0.269]$ & off-target & 0.996 \\
 &  & 40 & 0.201 & $[0.187, 0.214]$ & off-target & 0.996 \\
 &  & 60 & 0.152 & $[0.138, 0.166]$ & off-target & 0.997 \\
 &  & 80 & 0.107 & $[0.097, 0.118]$ & undecided & 0.997 \\
 &  & 120 & 0.051 & $[0.045, 0.058]$ & recovered & 0.986 \\
 & 0.5 & 20 & 0.499 & $[0.469, 0.527]$ & off-target & 0.991 \\
 &  & 30 & 0.403 & $[0.380, 0.427]$ & off-target & 0.995 \\
 &  & 40 & 0.289 & $[0.264, 0.314]$ & off-target & 0.995 \\
 &  & 60 & 0.167 & $[0.150, 0.186]$ & off-target & 0.997 \\
 &  & 80 & 0.092 & $[0.082, 0.104]$ & undecided & 0.995 \\
 &  & 120 & 0.037 & $[0.034, 0.040]$ & recovered & 0.980 \\
\midrule
\multicolumn{7}{@{}l}{\textbf{Maximum lag $L$}} \\
Knockoff & 1 & 20 & 0.351 & $[0.256, 0.444]$ & off-target & 0.759 \\
 &  & 30 & 0.258 & $[0.201, 0.316]$ & off-target & 0.957 \\
 &  & 40 & 0.168 & $[0.135, 0.200]$ & off-target & 0.969 \\
 &  & 60 & 0.159 & $[0.133, 0.185]$ & off-target & 0.981 \\
 &  & 80 & 0.129 & $[0.113, 0.149]$ & off-target & 0.985 \\
 &  & 120 & 0.116 & $[0.104, 0.128]$ & off-target & 0.989 \\
 & 3 & 20 & 0.640 & $[0.607, 0.672]$ & off-target & 0.986 \\
 &  & 30 & 0.472 & $[0.438, 0.505]$ & off-target & 0.978 \\
 &  & 40 & 0.331 & $[0.306, 0.355]$ & off-target & 0.971 \\
 &  & 60 & 0.211 & $[0.194, 0.227]$ & off-target & 0.933 \\
 &  & 80 & 0.140 & $[0.127, 0.151]$ & off-target & 0.856 \\
 &  & 120 & 0.009 & $[0.006, 0.012]$ & recovered & 0.567 \\
Spectral & 1 & 20 & 0.108 & $[0.071, 0.147]$ & undecided & 0.979 \\
 &  & 30 & 0.062 & $[0.043, 0.082]$ & recovered & 0.989 \\
 &  & 40 & 0.050 & $[0.033, 0.070]$ & recovered & 0.991 \\
 &  & 60 & 0.046 & $[0.036, 0.056]$ & recovered & 0.994 \\
 &  & 80 & 0.036 & $[0.027, 0.045]$ & recovered & 0.993 \\
 &  & 120 & 0.025 & $[0.020, 0.031]$ & recovered & 0.995 \\
 & 3 & 20 & 0.541 & $[0.509, 0.572]$ & off-target & 0.994 \\
 &  & 30 & 0.339 & $[0.306, 0.369]$ & off-target & 0.993 \\
 &  & 40 & 0.202 & $[0.182, 0.223]$ & off-target & 0.992 \\
 &  & 60 & 0.082 & $[0.072, 0.093]$ & recovered & 0.975 \\
 &  & 80 & 0.049 & $[0.041, 0.059]$ & recovered & 0.934 \\
 &  & 120 & 0.021 & $[0.019, 0.022]$ & recovered & 0.842 \\
\midrule
\multicolumn{7}{@{}l}{\textbf{Matched level $q_M{=}q$}} \\
Spectral & 0.05 & 20 & 0.486 & $[0.434, 0.535]$ & off-target & 0.990 \\
 &  & 30 & 0.261 & $[0.214, 0.310]$ & off-target & 0.990 \\
 &  & 40 & 0.130 & $[0.104, 0.160]$ & off-target & 0.991 \\
 &  & 60 & 0.047 & $[0.041, 0.054]$ & undecided & 0.994 \\
 &  & 80 & 0.024 & $[0.021, 0.027]$ & recovered & 0.987 \\
 &  & 120 & 0.010 & $[0.009, 0.011]$ & recovered & 0.947 \\
 & 0.2 & 20 & 0.667 & $[0.624, 0.704]$ & off-target & 0.995 \\
 &  & 30 & 0.474 & $[0.430, 0.519]$ & off-target & 0.998 \\
 &  & 40 & 0.314 & $[0.278, 0.353]$ & off-target & 0.998 \\
 &  & 60 & 0.155 & $[0.142, 0.169]$ & recovered & 0.997 \\
 &  & 80 & 0.095 & $[0.087, 0.104]$ & recovered & 0.995 \\
 &  & 120 & 0.055 & $[0.052, 0.058]$ & recovered & 0.977 \\
\bottomrule
\end{tabular}

\end{table}

\subsection{Post-hoc knockoff diagnostic}
\label{app:diagnostics}

We additionally evaluate the TSKI knockoff screen~\citep{TSKI2025} under a post-hoc diagnostic design with $N{=}20$, $H{=}1$, $T{=}600$, $L{=}2$, and $c\in\{0,2\}$ over five generator instances at each confounding level (Table~\ref{tab:latentaware}).
These runs lie outside the prespecified recovery-classification families, so we report descriptive statistics only and assign no recovery verdict.
Mean FDP already exceeds the reference level at $c{=}0$ ($0.23$) despite near-perfect power, and rises to $0.80$ at $c{=}2$ while power remains high.
LPCMCI receives no edge-level FDP or power.
Its native output is a partial ancestral graph, whose directed mark asserts ancestral direction together with adjacency rather than a one-hop direct edge, while the benchmark truth $E^\star$ is the support of $\boldsymbol{\Theta}$ and therefore one-hop.
The benchmark defines no latent-projected or ancestral ground truth to score that output against, so no direct-edge subset of it is currently defensible, which is the rule already stated in Appendix~\ref{app:interface}.

\begin{table}[htbp]
  \centering
  \fullwidthtabular
  \caption{Post-hoc diagnostics of the TSKI knockoff screen under the design $N{=}20$, $H{=}1$, $T{=}600$, $L{=}2$, and $c\in\{0,2\}$.
  These runs lie outside the prespecified classification families and receive no recovery verdict.}
  \label{tab:latentaware}
  \scriptsize
  \begin{tabular}{@{}llcccc@{}}
\toprule
Method & $c$ & Completed & Mean FDP & Mean power & Mean sel.\ edges \\
\midrule
Knockoff, TSKI (SDP) & $0.0$ & 5/5 & 0.228 & 1.000 & 28.8 \\
Knockoff, TSKI (SDP) & $2$ & 5/5 & 0.798 & 0.946 & 101.4 \\
\bottomrule
\end{tabular}

\end{table}

\subsection{Instantaneous outputs under confounding}
\label{app:lag0}
VARLiNGAM and DYNOTEARS also estimate an instantaneous block.
To describe how latent confounding affects it, we count the lag-0 pairs each method returns at $N{=}40$, $H{=}1$, and $T{=}600$, with VARLiNGAM counting the nonzero entries of its estimated lag-0 matrix and DYNOTEARS the lag-0 weights above its fixed threshold.
Because the generator has no direct lag-0 edges, these pairs are reported as a diagnostic rather than scored (Appendix~\ref{app:interface}).
Table~\ref{tab:lag0}a shows that strong confounding multiplies the number of lag-0 pairs for both methods, and that more than $92\%$ of them join variables that receive the latent driver at the same lag.
To examine the role of lag-0 modelling within DYNOTEARS, we rerun it on the same records with every lag-0 edge forbidden, leaving its penalties, solver, and lagged scoring unchanged (Table~\ref{tab:lag0}b).
Without confounding the two variants nearly agree.
At $c{=}2$, forbidding lag-0 edges raises lagged FDP and enlarges the selected set at nearly unchanged power.
Thus, within DYNOTEARS at this setting, allowing lag-0 edges attenuates but does not eliminate the confounding-related increase in lagged FDP.

\clearpage
\begin{table}[t]
  \centering
  \caption{Instantaneous outputs and a DYNOTEARS lag-0 ablation.
  (a)~Lag-0 pairs returned by each method.
  (b)~Lagged performance with lag-0 edges estimated or forbidden, with the change from forbidding them in parentheses.}
  \label{tab:lag0}
  \scriptsize
  \noindent\textit{(a) Instantaneous pairs returned by each method}\par\smallskip
\begin{tabular}{@{}lccc@{}}
\toprule
Method & Lag-0 pairs, $c{=}0$ & Lag-0 pairs, $c{=}2$ & Same latent-driver lag, $c{=}2$ (\%) \\
\midrule
DYNOTEARS & 3.6 & 215.5 & 93.8 \\
VARLiNGAM & 6.7 & 135.8 & 92.6 \\
\bottomrule
\end{tabular}
\par\medskip
\noindent\textit{(b) DYNOTEARS with lag-0 edges estimated versus forbidden}\par\smallskip
\begin{tabular}{@{}lcccccc@{}}
\toprule
& \multicolumn{2}{c}{Lagged FDP} & \multicolumn{2}{c}{Power} & \multicolumn{2}{c}{Selected-set size} \\
\cmidrule(lr){2-3}\cmidrule(lr){4-5}\cmidrule(lr){6-7}
$c$ & Estimated & Forbidden & Estimated & Forbidden & Estimated & Forbidden \\
\midrule
$0$ & 0.070 & 0.071 ($\uparrow$0.002) & 1.000 & 1.000 & 116.4 & 116.6 \\
$2$ & 0.569 & 0.735 ($\uparrow$0.166) & 0.942 & 0.935 & 238.0 & 383.4 \\
\bottomrule
\end{tabular}

\end{table}

\section{More Discussion}
\label{app:discussion}

This section supplies the criteria and the source-level evidence behind the compact coverage matrix in Table~\ref{tab:benchmark-overview}.

\subsection{Benchmark comparison criteria}
\label{app:relwork}
\label{app:relwork:criteria}

Table~\ref{tab:criteria} states the rule under which each column of Table~\ref{tab:benchmark-overview} is checked.
A check does not imply that the reported comparison isolates a pure $N$ or $T$ effect, and source-specific couplings are recorded in Table~\ref{tab:benchmarks}.
A blank means that the dimension was not reported in the checked paper or supplement, not that the platform could never support it.

\begin{table}[h]
  \centering
  \caption{Qualification rule for each column of Table~\ref{tab:benchmark-overview}.}
  \label{tab:criteria}
  \scriptsize
  \setlength{\tabcolsep}{4pt}
  \begin{tabularx}{\linewidth}{@{}lY@{}}
    \toprule
    Criterion & Qualification rule \\
    \midrule
    Ground truth & Evaluated instances have a known generating structure. An expert or constructed reference graph for real records does not suffice by itself, while a mixed benchmark qualifies when a reported subset meets the rule. \\
    Latent confounding & An experiment with an explicit hidden common cause or a corresponding confounding construction. \\
    Graded confounding & Multiple ordered levels, such as confounding strength, latent count or proportion, or confounder-link probability or density. A binary switch or unordered scenario categories do not qualify, and the ordered levels may be discrete. \\
    $N$ and $T$ variation & Reported evaluation over changes in both variable count and record length, crossed or separate. Configurability without evaluated results does not qualify, and neither prediction horizon nor sampling frequency is treated as record length. \\
    Multi-resolution evaluation & Separate scoring at two or more structural resolutions against the corresponding truth. Multiple metrics on one adjacency, multiple output types without resolution-specific scores, and lagged truth alone do not qualify. \\
    Error-target assessment & Explicit comparison of an error level with a prespecified target or reference level, and an assessment of attainment. Reporting FDP, FDR, or FPR values, or using an alpha level for test selection, does not qualify by itself. The comparison need not use this benchmark's tests or verdict labels. \\
    \bottomrule
  \end{tabularx}
\end{table}

\subsection{Benchmark Evidence}
\label{app:relwork:sources}
Table~\ref{tab:benchmarks} provides the source evidence underlying Table~\ref{tab:benchmark-overview}.

{\scriptsize
  \setlength{\tabcolsep}{1.2pt}
  \setlength{\LTleft}{0pt}
  \setlength{\LTright}{0pt}
  \renewcommand{\arraystretch}{1.08}
  \begin{longtable}{@{}L{\dimexpr0.21\linewidth-2.52pt}L{\dimexpr0.15\linewidth-1.80pt}L{\dimexpr0.16\linewidth-1.92pt}L{\dimexpr0.17\linewidth-2.04pt}L{\dimexpr0.15\linewidth-1.80pt}L{\dimexpr0.16\linewidth-1.92pt}@{}}
    \caption{Evidence underlying the benchmark comparison in Table~\ref{tab:benchmark-overview}.}
    \label{tab:benchmarks}\\
    \toprule
    Benchmark & Truth & Confounding & $N,T$ variation & Resolution & Metrics / target \\
    \midrule
    \endfirsthead
    \toprule
    Benchmark & Truth & Confounding & $N,T$ variation & Resolution & Metrics / target \\
    \midrule
    \endhead
    \midrule
    \multicolumn{6}{r}{Continued on next page}\\
    \endfoot
    \bottomrule
    \endlastfoot
    DGP suite \citep{Lawrence2021DGP}
      & Synthetic; exact full time graph
      & Latent nodes 0--20
      & Variable graph size; supplemental $T$ sweep
      & Lag-resolved links only
      & F1, nSHD; no prespecified target \\
    TimeGraph \citep{TimeGraph2025}
      & Synthetic; full lagged graph
      & Paired variants with and without a confounder
      & Baselines fix $N{=}4$, $T{=}500$; wider settings are generator options
      & One lagged-graph target
      & TPR, SHD, false-edge fraction; no prespecified target \\
    TCD-Arena \citep{TCDArena2026}
      & Synthetic SCM graphs
      & Five ordered sufficiency-violation levels
      & $T\!\in\!\{250,1000\}$; $(N,L)\!\in\!\{(5,3),(7,4)\}$
      & Window, summary and instantaneous, scored separately
      & nSHD, F1, AUROC; no prespecified target \\
    CausalCompass \citep{CausalCompass2026}
      & Synthetic SCM graph
      & Confounder-link density $\zeta\!\in\!\{.1,\ldots,.9\}$
      & $N\!\in\!\{10,15\}$; $T\!\in\!\{500,1000\}$
      & Summary/window outputs; scores use 2-D adjacencies
      & AUROC, AUPRC, NSHD; no prespecified target \\
    CausalDynamics \citep{CausalDynamics2025}
      & Synthetic ODE/SDE and climate graphs
      & Confounder on/off; partial vs.\ full observability
      & $N\!\in\!\{3,5,10\}$; $T{=}1000$ fixed
      & Summary adjacency only
      & AUROC, AUPRC, SHD; no prespecified target \\
    CausalTime \citep{CausalTime2024}
      & Realism-oriented synthetic; derived pair graph
      & Causal sufficiency by default; hidden-node variant in supplement
      & Source domains and missing-data variant; no controlled $N/T$ comparison
      & Off-diagonal directed pairs
      & AUROC, AUPRC; no prespecified target \\
    CausalRivers \citep{CausalRivers2025}
      & Real records; constructed river reference
      & Common parents removed in confounder subgraphs
      & Three/five-node subgraphs; full series vs.\ four-week windows
      & Directed summary links
      & AUROC; no prespecified target \\
    CauseMe/C4C \citep{C4C2020}
      & Synthetic, hybrid and real; known or domain references
      & Unobserved-driver challenge
      & Evaluated $N/T$ combinations across tasks
      & Lag-collapsed connectivity
      & ROC AUC; no prespecified target \\
    SAVAR \citep{SAVAR2022}
      & Synthetic mode-level teleconnections
      & Not a focal variation
      & $T$ and spatial resolution
      & Graph and mode recovery
      & Structural recovery metrics \\
    PCMCI tasks \citep{PCMCI2019}
      & Synthetic direct lagged-edge truth
      & Dataset-specific conditions
      & Dataset- and task-specific
      & Lagged links
      & Graph-recovery metrics \\
    Industrial benchmark \citep{MogensenIndustrial2023}
      & Real records; expert reference
      & Not experimentally varied
      & Not controlled
      & Rolled graph
      & Reference-graph recovery \\
    CausalProfiler \citep{CausalProfiler2025}
      & User-configured synthetic truth
      & Configurable; no fixed evaluation
      & Configurable; no fixed evaluation
      & User-configured
      & Task-dependent \\
    \midrule
    \rowcolor{black!5}\textbf{\bench} (ours)
      & Synthetic; exact direct lagged-edge truth
      & Strength $c$ and driver count $H$
      & Crossed $(N,H,T)$ grid; separate $c$ and $T$ slices
      & Directed pairs and lagged edges
      & Pair AUPR/F1, lag accuracy, FDP/power; error-target classification in prespecified families \\
  \end{longtable}
}

\subsection{Adjacent work outside the formal comparison}
\label{app:relwork:adjacent}
On the $(N,H)$ and crossed $(N,H,T)$ grids, formal recovery classification is restricted to the three prespecified selectors with native lagged selected sets against the direct-edge truth.
The separate record-length family also includes ParCorr--BH, whose lagged set is formed by the benchmark's fixed multiple-testing rule (Appendix~\ref{app:classification}).

\textbf{Adjacent estimators.} Factor-augmented VARs target structural analysis using a large information set~\citep{BernankeBoivinEliasz2005}, while the published VAR(1) formulation of low-rank structured-sparse VAR estimates a sparse Granger-interaction component after accounting for latent effects, rather than a common $q$-controlled lagged-edge set~\citep{BasuLiMichailidis2019}.
PAG and related ancestral-graph outputs likewise require latent-projected truth rather than the direct lagged-edge target used here~\citep{LPCMCI2020,MalinskySpirtes2018,TSICD2023}.

\textbf{External realism benchmarks.} CausalTime provides realism-oriented synthetic data with a summary-graph target, and CausalRivers provides real records with a constructed river reference~\citep{CausalTime2024,CausalRivers2025}.
Under the current target semantics, they could support projected pair-level external comparisons, but neither supplies the controlled $c,H,N,T$ axes and exact lag-resolved direct-edge truth required for formal recovery analysis.

\subsection{Why a linear-Gaussian generator}
The generator is a controlled instrument, not a claim about how observed systems behave.
Three properties follow from that choice and are what the evaluation needs.
The direct-edge target is exact, because $E^\star$ is the support of $\boldsymbol{\Theta}$ rather than an estimate or an expert annotation, so realized FDP is measured against a known set instead of a proxy.
The latent confounding term is scaled by a single scalar, so $c$ moves the amount of confounding while the layout, $\boldsymbol{\Theta}$, and the direct-edge truth stay fixed, which is what makes a structure-matched comparison across strengths possible.
The axes separate, so the number of observed variables, the record length, and the latent-driver count each move without changing what the benchmark is scoring.
A more realistic generator would give up at least one of these, and with it the ability to attribute a change in error control to confounding rather than to a change in the target.
The cost is that every result here is a statement about this regime, which is why the recovery claims are reported per selector and per evaluated grid rather than as properties of a method.

\subsection{What \bench{} does not establish}
Formal verdicts cover the prespecified selector families only, and every other evaluated method is compared descriptively.
A right-censored threshold lies beyond the evaluated grid if it exists; an unresolved status does not locate one.
The layers report separate quantities and \pole{} defines no composite, so a method that ranks pairs well and controls error poorly is not ordered against one that does the reverse.
Structured outputs such as partial ancestral graphs are declared but not scored, because the benchmark defines no latent-projected truth for them (Appendix~\ref{app:diagnostics}).

\subsection{Limitations and future directions}
\label{app:limitations}
The evaluated systems are synthetic and the grids are finite, so the boundary is located only among the sampled values.
Extending the analysis to broader nonlinear dynamics would test whether the same regimes survive when the direct-effect map is no longer the identity, and real observational records with independently established causal structure would test whether they survive outside a generator altogether.
A separate evaluation track for LPCMCI and related methods would derive and validate latent-projected references and mark-aware scoring rules for partial ancestral graphs, using the retained observed and latent structural metadata.
A theoretical explanation of the recovery boundary remains open.

\end{document}